%% file: main.tex
\documentclass{article}

\usepackage{microtype}
\usepackage{graphicx}
\usepackage{booktabs} %

\usepackage[breaklinks]{hyperref}

\usepackage[preprint]{icml2027}
\hypersetup{pdfsubject={Preprint}}

\usepackage{latexsym}
\usepackage[T1]{fontenc}
\usepackage[utf8]{inputenc}
\usepackage{inconsolata}
\usepackage{xurl}  %

\usepackage{amsmath,amssymb}
\usepackage{xcolor}
\usepackage{tikz}
\usepackage{fontawesome5}
\usetikzlibrary{decorations.pathreplacing}

\newcommand{\ours}{LoFaR}                          %
\newcommand{\oursfull}{Low-Frequency Far-field RoPE}  %
\newcommand{\Lr}{L_{\mathrm{n}}} %
\newcommand{\js}{j_{\mathrm{s}}}
\newcommand{\ns}{n_{\mathrm{s}}}

\newcommand{\pk}[1]{\,{\scriptsize(#1)}}  %
\definecolor{rankink}{RGB}{28,78,128}
\definecolor{crowngold}{RGB}{214,158,0}
\definecolor{crownsilver}{RGB}{138,146,156}
\definecolor{crownbronze}{RGB}{176,106,44}
\newcommand{\rk}[1]{{\footnotesize\textcolor{rankink}{(#1)}}}  %
\newcommand{\rkc}[2]{{\footnotesize\textcolor{rankink}{(#2)}\hspace{1.5pt}\textcolor{#1}{\scriptsize\faCrown}}}
\newcommand{\rkg}[1]{\rkc{crowngold}{#1}}    %
\newcommand{\rks}[1]{\rkc{crownsilver}{#1}}
\newcommand{\rkb}[1]{\rkc{crownbronze}{#1}}

\DeclareMathOperator{\Real}{Re}

\definecolor{querycol}{HTML}{C21E56}
\tikzset{
  cell/.style={draw=black!30, minimum width=0.5cm, minimum height=0.46cm, inner sep=0pt, font=\scriptsize, anchor=center},
  farc/.style={fill=black!7},
  recentc/.style={fill=teal!18},
  queryc/.style={fill=querycol!22, draw=querycol, thick},
  offc/.style={draw=black!12, densely dotted, fill=white},
  rowlab/.style={anchor=east, font=\footnotesize, inner sep=1pt},
  brace/.style={decorate, decoration={brace, mirror, amplitude=3pt}, black!60},
  bracelab/.style={font=\scriptsize, black!70, anchor=north, inner sep=1pt},
  paneltitle/.style={anchor=west, font=\footnotesize\bfseries, inner sep=1pt},
}

\newcommand{\idrow}[4]{%
  \node[rowlab] at (-0.1, #1) {#2};
  \foreach \v [count=\i from 1] in {#3} {%
    \pgfmathsetmacro{\x}{(\i-0.5)*0.5}%
    \ifnum\i>23 \node[cell, queryc] at (\x, #1) {\v};%
    \else\ifnum\i<#4 \node[cell, farc] at (\x, #1) {\v};%
    \else \node[cell, recentc] at (\x, #1) {\v};\fi\fi
  }}

\icmltitlerunning{\ours{}: Understanding RoPE and Extending Models Far Beyond Their Training Length Efficiently}

\begin{document}

\twocolumn[
  \icmltitle{\ours{}: Understanding RoPE and Extending Models\texorpdfstring{\\}{ }Far Beyond Their Training Length Efficiently}

  \icmlsetsymbol{equal}{*}

  \icmlsetsymbol{joint}{$\blacklozenge$}

\begin{icmlauthorlist}
\icmlauthor{Yintao Tai}{ed}
\icmlauthor{Weixian Waylon Li}{ed}
\icmlauthor{Antonio Vergari}{ed,joint}
\icmlauthor{Frank Keller}{ed,joint}
\end{icmlauthorlist}

\icmlaffiliation{ed}{School of Informatics, University of Edinburgh, Edinburgh, United Kingdom}

\icmlcorrespondingauthor{Frank Keller}{keller@inf.ed.ac.uk}

  \icmlkeywords{Long Context, Context Extension, Position Encoding, RoPE, Attention Sinks, Large Language Models}

  \vskip 0.3in
 ]
 
\printAffiliationsAndNotice{$\blacklozenge$Joint supervision. Code: \url{https://github.com/TYTTYTTYT/LoFaR}.}  %

\input{sections/abstract}
\input{sections/intro}
\input{sections/prelim}
\input{sections/analysis}

\input{sections/method}
\input{sections/experiments}
\input{sections/related_main}
\input{sections/limitations}

\section*{Author Contributions}
\input{contributions}

\section*{Acknowledgements}
\input{acknowledgements}

\input{sections/impact}

\bibliography{references}
\bibliographystyle{icml2027}

\newpage
\appendix
\input{sections/related}
\input{sections/appendix}

\end{document}

%% file: sections/abstract.tex
\begin{abstract}
Rotary position embedding (RoPE) rotates bands of query and key embeddings at frequencies spanning several orders of magnitude.
In this work, we ask whether all bands in RoPE are always necessary.
For each band and context distance, we analyze whether a model uses it to keep track of position or content, or does not use it at all.
We find that for distant tokens, high- and mid-frequency bands can be omitted, and for near tokens, they mainly provide a static distance bias in attention.
Building on these findings, we propose \ours{} (\oursfull{}), a position encoding that removes the disposable bands for distant tokens, calibrates attention with the sink tokens as a reference, and assumes a fixed distance for distant tokens.
\ours{} can extend the context window of RoPE-based LLMs without any training, while reducing memory and compute.
We evaluate our approach on six models with different training context lengths and architectures, including full-attention and hybrid models.
Against seven training-free context-extension methods, \ours{} achieves the best average rank over seven long-context benchmarks for five of the six models.
It achieves the highest multi-needle pass rate at the longest lengths for four models, and extends Llama-3-8B to 4M tokens on passkey retrieval, $512\times$ its training window.
\end{abstract}

%% file: sections/intro.tex
\section{Introduction}\label{sec:intro}

\begin{figure}[t]
\centering
\includegraphics[width=\columnwidth]{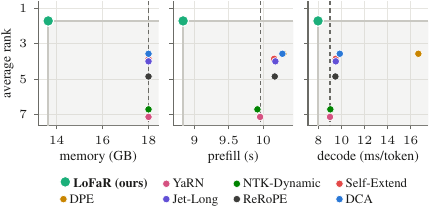}
\caption{\textbf{Among the compared methods, only \ours{} uses less memory and time than the unmodified model (dashed lines), while ranking first.} Average rank on seven long-context benchmarks against cost for one 128k prompt on Llama-3-8B.}
\label{fig:teaser}
\end{figure}

\begin{figure*}[t]
\centering
\includegraphics[width=\textwidth]{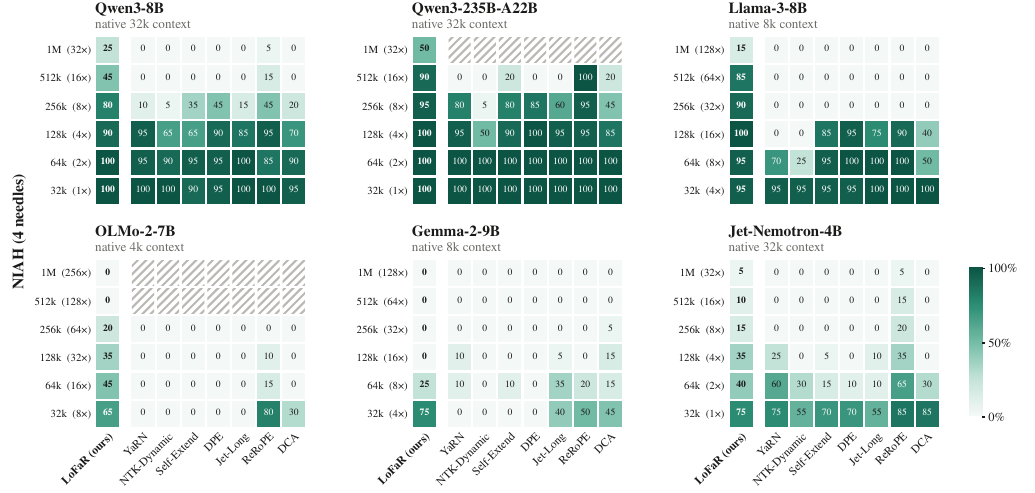}
\caption{\textbf{\boldmath On four of the six models, \ours{} has the highest multi-needle pass rate at the longest lengths.} Pass rate by length (in parentheses: multiple of the training window); 20 items per cell (10 for Qwen3-235B-A22B beyond 256k and for \ours{} on OLMo-2-7B at 1M); hatched: the cache does not fit on our GPUs.}
\label{fig:retrieval}
\end{figure*}

\begin{figure}[t]
\centering
\includegraphics[width=\columnwidth]{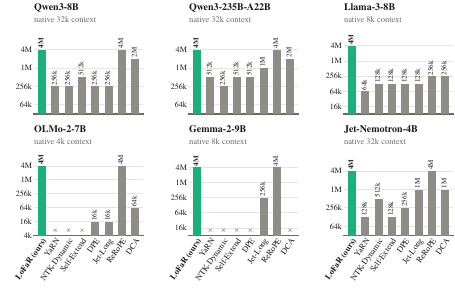}
\caption{\textbf{\boldmath Of the eight methods, only \ours{} answers every NIAH (passkey) sample at 4M tokens on all six models, up to $1024\times$ the training window.} Each bar ends at the longest length with every sample correct; $\times$: fails at the first length beyond the training window.}
\label{fig:passkey}
\end{figure}

Most modern large language models (LLMs) use rotary position embedding \citep[RoPE;][]{rope}.
RoPE rotates pairs of query and key dimensions, which we refer to as bands, at frequencies spanning several orders of magnitude to encode the relative distance between tokens.
Yet models trained with RoPE degrade sharply beyond their training length.
Since training on long contexts is expensive \citep{ultralong}, making LLMs work far beyond their training length without further training is highly desirable.
Therefore, a line of training-free methods extends the context by rescaling or reusing the positions of RoPE \citep{pi,ntkdynamic,rerope,yarn,dca,selfextend,dpe,jetlong}; however, their usable range remains limited.

\citet{roundandround} find that the low-frequency bands carry most of the content and propose to leave part of the dimensions unrotated, as recent models such as Gemma~4 \citep{gemma4} and Qwen3.5 \citep{qwen35} do, whereas \citet{drop} drop RoPE after pretraining, at the cost of further training.
\citet{duoattention} find that attention heads take on different roles, streaming heads attending to the near tokens and retrieval heads reading far ones, and \citet{staticattn} find that the attention of some heads is static: it can be replaced by a function of position alone, at a small cost in perplexity.

To fill this gap, we propose a novel analysis that separates the position from the content of the high-, mid- and low-frequency band groups, for near and for far tokens.
We use three interventions: \emph{removal} takes out the whole contribution of the group; a \emph{random phase} takes out its position and content but keeps its magnitude; and \emph{position-only attention} takes out its content but keeps its position (Section~\ref{sec:analysis} describes them).
Further, we evaluate how each group of bands serves the streaming and the retrieval heads \citep{streamingllm,retrievalhead,duoattention,li2026spectral}.

We obtain four findings:
\textbf{(1)} For near tokens, the high- and mid-frequency bands mainly provide a positional bias, mostly in streaming heads, while the low-frequency bands carry content.
\textbf{(2)} For far tokens, high- and mid-frequency bands act like noise and can be dropped.
\textbf{(3)} Recalibrating attention against the logit of the attention sinks improves performance on long-context tasks beyond the training window.
\textbf{(4)} We find an analytic solution for the distance function that \citet{staticattn} obtain by training to replace static attention heads, and we re-purpose it as an analysis method, since it separates the position information from the content.

Based on these findings, we propose the new positional encoding method \ours{} (\oursfull{}), which drops the high- and mid-frequency bands of far tokens, holds all far tokens at the same position, and calibrates far tokens against the attention sinks.

Against seven training-free methods, \ours{} achieves the best average rank on seven long-context benchmarks for five of six models (tied on one, Table~\ref{tab:long}), with the largest margins on the models extended the most, and it is the only one that reduces memory and computation time.
We release the engine that implements \ours{} and all baselines with the same optimizations (Appendix~\ref{app:engine}).

%% file: sections/prelim.tex
\section{Preliminaries}\label{sec:prelim}

\paragraph{Attention with RoPE.}
For clarity, we state all formulas for a single attention head; Appendix~\ref{app:heads} extends them to multi-head and grouped-query attention.
For each token, a head computes a query $\mathbf{q}_m$, a key $\mathbf{k}_n$ and a value $\mathbf{v}_n$ in $\mathbb{R}^d$
, where $m$ and $n$ are positions.
RoPE treats a query or a key as $d/2$ complex numbers, one per \emph{band}, and rotates band $j$ at position $m$ by the angle $m\theta_j$, where $\theta_j = \Theta^{-2j/d}$ is the frequency of the band and $\Theta$ the base frequency.
The logit between query $m$ and key $n$ is then
\begin{equation}
    \ell(m, n) = \Real \Big[ \sum_{j} \mathbf{q}_{m}^{j}\, \overline{\mathbf{k}_{n}^{j}}\; e^{i (m - n)\theta_j} \Big],
    \label{eq:rope}
\end{equation}
so position enters only through the distance $m - n$.
The head attends to the keys $n \le m$ with the weights
\begin{equation}
    a(m, n) = \frac{\exp\big(\ell(m, n) / \sqrt{d}\big)}{\sum_{n' \le m} \exp\big(\ell(m, n') / \sqrt{d}\big)}
    \label{eq:attn}
\end{equation}
and outputs $\sum_{n \le m} a(m, n)\, \mathbf{v}_n$.

\paragraph{Fields, band groups and sinks.}
For a query at position $m$, we call the keys within distance $\Lr$, with $\Lr$ smaller than the training window $L$ of the model ($768$ to $8{,}192$ tokens in our models, Appendix~\ref{app:tuning}), the \emph{near field} and all earlier keys the \emph{far field}.
Figure~\ref{fig:ids} gives an example.
We split the bands into three groups: high-frequency bands complete a turn within a few hundred tokens, low-frequency bands cover less than half a turn across the near field, and mid-frequency bands lie in between.
Since $\theta_j$ falls with $j$, the low-frequency bands form a suffix $\mathcal{J} = \{j \ge \js\}$ of the bands, and we choose its first index $\js$ per model by search (Appendix~\ref{app:tuning}).
Finally, the first $\ns$ tokens of a sequence are the attention \emph{sinks} \citep{streamingllm}.

%% file: sections/analysis.tex
\section{How Do Models Use RoPE?}\label{sec:analysis}

We answer this question in a coarse-to-fine order.
We first examine whether each group of bands is necessary in each field, by applying the \textbf{removal} intervention to every (group, field) combination.
For combinations found to be indispensable, we then examine whether the model uses them for position, for content, or only for magnitude, by applying the \textbf{random phase} and \textbf{position-only attention} interventions to them.
The \textbf{random phase} intervention rotates each band of a group in one field by a random angle, so it removes both the content and the position information but keeps the magnitude of that group.
The \textbf{position-only attention} intervention removes the content but keeps the position information that RoPE encodes for a group in one field.
Finally, we apply both interventions to the streaming and the retrieval heads separately, to see what each kind of head uses RoPE for.
We also find that our position-only attention is a training-free closed-form solution of the distance function that \citet{staticattn} fit for their static attention heads.

Formally, each intervention modifies only the terms in Equation~\eqref{eq:rope} that correspond to interactions between the query at position $m$ and keys at positions $n$ within a single field, and only for one band group $\mathcal{G}$. 
All other terms remain unchanged.
\textbf{Removal} drops these terms, so that the logit becomes $\Real\big[\sum_{j \notin \mathcal{G}} \mathbf{q}_{m}^{j}\, \overline{\mathbf{k}_{n}^{j}}\, e^{i (m - n)\theta_j}\big]$.
\textbf{A random phase} replaces the phase $n\theta_j$ of every key in each band $j \in \mathcal{G}$ by an independent angle $\phi_{n, j}$ drawn uniformly from $[0, 2\pi)$, so that the term of band $j$ becomes $\Real\big[\mathbf{q}_{m}^{j}\, \overline{\mathbf{k}_{n}^{j}}\, e^{i (m\theta_j - \phi_{n, j})}\big]$.
\textbf{Position-only attention} replaces the query and the key of each band $j \in \mathcal{G}$ by their means over positions, $\bar{\mathbf{q}}^{j}$ and $\bar{\mathbf{k}}^{j}$, taken over eight PG-19 books, so that the term of band $j$ becomes
$\Real\big[\bar{\mathbf{q}}^{j}\,\overline{\bar{\mathbf{k}}^{j}}\; e^{i (m - n)\theta_j}\big]$, a function of the distance $m - n$ alone.

We study four models of different architecture: Llama-3-8B with full attention, Qwen3-8B with full attention and normalized queries and keys, Gemma-2-9B with alternating sliding-window and full-attention layers, and Jet-Nemotron-4B (Jet-4B) with linear-attention, sliding-window and full-attention layers.
We stay within their training windows and measure language modeling by perplexity and retrieval by NIAH (passkey); Appendix~\ref{app:analysis} gives the details.

\begin{table}[htbp]
\caption{\textbf{Removal hurts for each group of the near field, but in the far field only for low-frequency bands.} Perplexity within the training windows (32k for Qwen3-8B and Jet-4B, 8k otherwise); NIAH (passkey) accuracy in parentheses where below 100.}
\label{tab:remove}
\centering
\small
\resizebox{\columnwidth}{!}{\setlength{\tabcolsep}{2pt}\input{tables/ladder_remove}}
\end{table}

\subsection{Which Bands Does Each Distance Need?}\label{sec:remove}

Table~\ref{tab:remove} reports the effects of removing each frequency group from the near or the far field.
In the near field, removing each group increases perplexity on all four models, strongly on Llama-3-8B and Qwen3-8B and less on Gemma-2-9B and Jet-4B, whose sliding-window and linear-attention layers presumably take over part of the work on near tokens.
In the far field, removing the high- or mid-frequency bands, or both, does not change the perplexity or the passkey accuracy, whereas removing the low-frequency bands severely impairs the retrieval of far passkeys.
Far beyond the training window, removing the far high- and mid-frequency bands even lowers perplexity, increasingly with the length (Table~\ref{tab:bands128} in Appendix~\ref{app:analysis}): with many far tokens, their phases in these bands appear to act like noise.
\textbf{Thus, each group of bands contributes in the near field, whereas dropping the high- and mid-frequency bands of the far field does not change the scores we evaluate.}

To verify that the far high- and mid-frequency bands are also dispensable on more complex long-context benchmarks, we drop them from Qwen3-4B-Instruct-2507, trained on a 256k window: on LME, RULER, LongBench v1 and v2 and InfiniteBench, two scores rise and three fall, each by at most 1.4 points (Table~\ref{tab:farnative} in Appendix~\ref{app:analysis}).

\subsection{Position, Magnitude or Content?}\label{sec:content}

\begin{table}[htbp]
\caption{\textbf{Random phase and position-only attention on the five cells that
removal shows are needed.}
Perplexity within the training windows; NIAH (passkey) accuracy in parentheses where below 100.}
\label{tab:step2}
\centering
\small
\resizebox{\columnwidth}{!}{\input{tables/ladder_step2}}
\end{table}

Table~\ref{tab:step2} applies the random phase and position-only attention to the five cells that removal shows are needed (see Table~\ref{tab:remove}).
In each cell, the random phase hurts about as much as removal or more, so keeping the magnitude of a contribution does not help.
In the far field, both interventions severely impair far passkey retrieval (except within the sliding windows of Gemma-2-9B), but position-only attention brings perplexity back to within 8\% of the unmodified models.
In the near field, position-only attention on the high- and mid-frequency bands preserves passkey retrieval and reduces the increase in perplexity, nearly all of it on Gemma-2-9B and Jet-4B, whereas position-only attention on the low-frequency bands severely impairs passkey retrieval on the full-attention models.
\textbf{Thus, the near high- and mid-frequency bands mainly provide position, whereas the low-frequency bands carry content, which far tokens need for retrieval but not for language modeling.}

\begin{table}[htbp]
\caption{\textbf{The positional bias of the near high- and mid-frequency bands serves mainly streaming heads.} Perplexity with position-only attention or removal in the top 10\% of heads marked as streaming or retrieval by DuoAttention; NIAH (passkey) accuracy stays at 100\% in every setting.}
\label{tab:static}
\centering
\small
\resizebox{\columnwidth}{!}{\input{tables/static_heads}}
\end{table}

Table~\ref{tab:static} restricts the interventions to the tenth of the heads that DuoAttention \citep{duoattention} marks most clearly as streaming or as retrieval heads, on the full-attention models.
In the streaming heads, removing the near high-frequency bands raises the perplexity of Llama-3-8B from 11.9 to 35.2, whereas their position-only attention leaves it unchanged; in the retrieval heads, removing them changes it by less than 2\%.
\textbf{Thus, the positional bias of the near high- and mid-frequency bands serves mainly the streaming heads.}

\subsection{How RoPE Works for Static Attention}\label{sec:closed}

\begin{table}[htbp]
\caption{Perplexity on held-out PG-19 at 512 tokens when a share of the selected heads is replaced, with $\rho$ fitted or in closed form.}
\label{tab:saf}
\centering
\small
\resizebox{\columnwidth}{!}{\input{tables/saf_main}}
\end{table}

\citet{staticattn} find that the attention of some heads is static, in that it can be replaced by a function of position alone, $\hat{a}(m, n) \propto \exp(\alpha_n + \rho(m - n))$, which needs no query-key product at all.
$\alpha$ and $\rho$ are vectors of absolute and relative position biases, fitted to the mean attention of those heads by gradient descent.
Applying position-only attention over all bands gives $\rho$ in closed form, with nothing fitted,
\begin{equation}
    \rho(\Delta) = \Real \Big[ \sum_{j} \bar{\mathbf{q}}^{j}\, \overline{\bar{\mathbf{k}}^{j}}\; e^{i \Delta \theta_j} \Big] \big/ \sqrt{d} .
    \label{eq:rho}
\end{equation}
Table~\ref{tab:saf} shows that \textbf{the fitted $\rho$ can be replaced by the closed-form $\rho$ at no extra cost in perplexity, so the distance profile of a static head needs no training}.

%% file: tables/ladder_remove.tex
\begin{tabular}{@{}l rrrr rrrr@{}}
\toprule
 & \multicolumn{4}{c}{Near field} & \multicolumn{4}{c}{Far field} \\
\cmidrule(lr){2-5} \cmidrule(l){6-9}
Remove & Llama & Qwen & Jet & Gemma & Llama & Qwen & Jet & Gemma \\
\midrule
none & 11.9 & 12.8 & 11.5 & 11.8 & 11.9 & 12.8 & 11.5 & 11.8 \\
\midrule
high & 754\pk{0} & 1.3k\pk{0} & 12.8 & 32.3\pk{67} & 11.9 & 12.8 & 11.5 & 11.8 \\
mid & 43.3 & 122\pk{23} & 12.7 & 12.5 & 11.9 & 12.8 & 11.5 & 11.8 \\
low & 7.5k\pk{0} & 367\pk{0} & 12.8\pk{30} & 18.5\pk{80} & 4.4k\pk{0} & 71.2\pk{0} & 12.7\pk{17} & 69.4\pk{0} \\
high + mid & 686\pk{0} & 2.1k\pk{0} & 14.5 & 35.1\pk{70} & 11.9 & 12.8 & 11.5 & 11.8 \\
\bottomrule
\end{tabular}

%% file: tables/ladder_step2.tex
\begin{tabular}{@{}l rrrr@{}}
\toprule
Field, bands & Llama & Qwen & Jet & Gemma \\
\midrule
No intervention & 11.9 & 12.8 & 11.5 & 11.8 \\
\midrule
\multicolumn{5}{c}{Intervention: \emph{random phase}} \\
Near, high & 586\pk{0} & 889\pk{0} & 12.7 & 28.0\pk{43} \\
Near, mid & 63.8 & 302\pk{0} & 12.6 & 12.7 \\
Near, low & 36.4k\pk{0} & 3.8k\pk{0} & 14.6\pk{0} & 130\pk{0} \\
Near, high + mid & 453\pk{0} & 1.8k\pk{0} & 14.3 & 31.8\pk{67} \\
Far, low & 21.0k\pk{0} & 3.8k\pk{0} & 14.6\pk{0} & 194\pk{0} \\
\midrule
\multicolumn{5}{c}{Intervention: \emph{position-only attention}} \\
Near, high & 29.6 & 24.1 & 11.6 & 12.9 \\
Near, mid & 13.1 & 18.0 & 11.6 & 11.9 \\
Near, low & 76.2\pk{0} & 186\pk{0} & 12.5\pk{97} & 16.5\pk{90} \\
Near, high + mid & 65.9\pk{23} & 64.0\pk{87} & 11.8 & 14.0\pk{97} \\
Far, low & 12.8\pk{17} & 13.2\pk{17} & 11.6\pk{17} & 12.4\pk{43} \\
\bottomrule
\end{tabular}

%% file: tables/static_heads.tex
\begin{tabular}{@{}l rr rr@{}}
\toprule
 & \multicolumn{2}{c}{Llama (unmodified: 11.9)} & \multicolumn{2}{c}{Qwen (unmodified: 12.8)} \\
\cmidrule(lr){2-3} \cmidrule(l){4-5}
Near bands & Streaming & Retrieval & Streaming & Retrieval \\
\midrule
\multicolumn{5}{c}{Intervention: \emph{position-only attention}} \\
high & 11.9 & 11.9 & 13.1 & 13.0 \\
mid & 11.9 & 11.9 & 13.1 & 13.0 \\
high + mid & 12.2 & 12.0 & 13.6 & 13.3 \\
\midrule
\multicolumn{5}{c}{Intervention: \emph{removal}} \\
high & 35.2 & 12.0 & 14.6 & 12.8 \\
mid & 14.2 & 12.1 & 14.3 & 13.1 \\
high + mid & 37.2 & 13.2 & 16.1 & 13.3 \\
\bottomrule
\end{tabular}

%% file: tables/saf_main.tex
\begin{tabular}{@{}l rrrr rrrr@{}}
\toprule
 & \multicolumn{4}{c}{Qwen3-8B} & \multicolumn{4}{c}{Llama-3-8B} \\
\cmidrule(lr){2-5} \cmidrule(l){6-9}
Heads replaced & 1\% & 2\% & 5\% & 10\% & 1\% & 2\% & 5\% & 10\% \\
\midrule
Unmodified & \multicolumn{4}{c}{18.0} & \multicolumn{4}{c}{17.3} \\
Fitted $\rho$ & 20.2 & 21.7 & 22.5 & 24.8 & 76.0 & 71.0 & 74.2 & 121 \\
Closed-form $\rho$ & 20.2 & 21.4 & 21.8 & 24.0 & 77.5 & 69.7 & 73.4 & 121 \\
\bottomrule
\end{tabular}

%% file: sections/method.tex
\section{Method}\label{sec:method}

Building on the findings of Section~\ref{sec:analysis}, we design a new position encoding, \ours{}.
It removes the high- and mid-frequency bands of the far field and holds the low-frequency bands of the far field at a fixed distance from the current query.
To calibrate the logits, we use the logits of the sinks as a reference: far logits below it are lowered, and those above it are raised.

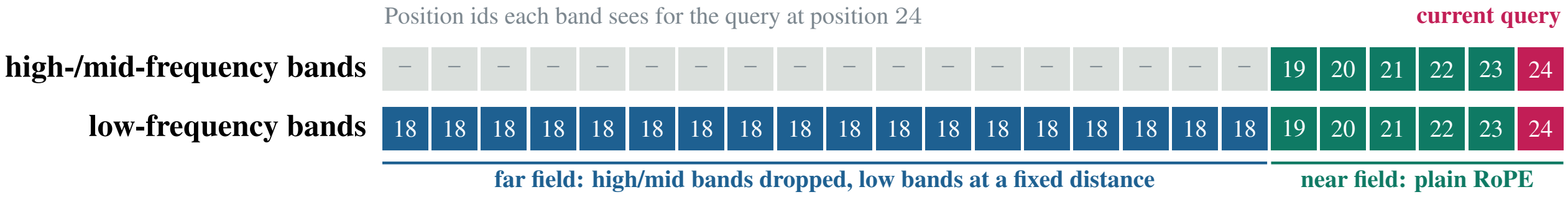
\begin{figure*}[t]
\centering
\definecolor{idrecent}{HTML}{0F7A64}\definecolor{idlow}{HTML}{1E6091}\definecolor{iddrop}{HTML}{DADFDC}\definecolor{iddroptext}{HTML}{7B868E}
\resizebox{0.97\textwidth}{!}{%
\begin{tikzpicture}[idc/.style={minimum width=0.46cm, minimum height=0.44cm, inner sep=0pt, font=\scriptsize, anchor=center}]
\node[anchor=west, font=\scriptsize, text=iddroptext, inner sep=1pt] at (0, 3.42) {Position ids each band sees for the query at position $24$};
\node[anchor=east, font=\scriptsize\bfseries, text=querycol, inner sep=1pt] at (12, 3.42) {current query};
\node[anchor=east, font=\footnotesize\bfseries, inner sep=1pt] at (-0.1, 2.9) {high-/mid-frequency bands};
\node[anchor=east, font=\footnotesize\bfseries, inner sep=1pt] at (-0.1, 2.3) {low-frequency bands};
\foreach \i in {1,...,24} {%
  \pgfmathsetmacro{\x}{(\i-0.5)*0.5}%
  \ifnum\i<19
    \node[idc, fill=iddrop, text=iddroptext] at (\x, 2.9) {--};%
    \node[idc, fill=idlow, text=white] at (\x, 2.3) {18};%
  \else\ifnum\i=24
    \node[idc, fill=querycol, text=white] at (\x, 2.9) {\i};%
    \node[idc, fill=querycol, text=white] at (\x, 2.3) {\i};%
  \else
    \node[idc, fill=idrecent, text=white] at (\x, 2.9) {\i};%
    \node[idc, fill=idrecent, text=white] at (\x, 2.3) {\i};%
  \fi\fi}
\draw[idlow, line width=0.8pt] (0.02, 1.95) -- (8.98, 1.95);
\draw[idrecent, line width=0.8pt] (9.02, 1.95) -- (11.98, 1.95);
\node[anchor=north, font=\scriptsize\bfseries, text=idlow, inner sep=2pt] at (4.5, 1.95) {far field: high/mid bands dropped, low bands at a fixed distance};
\node[anchor=north, font=\scriptsize\bfseries, text=idrecent, inner sep=2pt] at (10.5, 1.95) {near field: plain RoPE};
\end{tikzpicture}}
\caption{\textbf{\ours{} keeps RoPE for near tokens; for far tokens, it drops the high- and mid-frequency bands and holds the low-frequency bands at one distance.}}
\label{fig:ids}
\end{figure*}

\subsection{Position Scheme}\label{sec:scheme}

In the near field, where $m - n \le \Lr$, every band of every token keeps its true position, so the logit $\hat{\ell}$ of \ours{} is the same as the RoPE's logit:
\begin{equation}
    \hat{\ell}(m, n) = \ell(m, n) .
    \label{eq:near}
\end{equation}
In the far field, where $m - n > \Lr$, only the low-frequency bands $\mathcal{J}$ are kept and scored at the single distance $\Lr$, while all other bands are dropped:
\begin{equation}
    \hat{\ell}(m, n) = \Real \Big[ \sum_{j \in \mathcal{J}} \mathbf{q}_{m}^{j}\, \overline{\mathbf{k}_{n}^{j}}\; e^{i \Lr \theta_j} \Big] .
    \label{eq:far}
\end{equation}
The sinks use Equation~\ref{eq:far} for their low-frequency bands and keep their other bands at the true distance.

Every far key thus carries the same positional phase, namely that of a key at the far end of the near field, so these keys are read as far.
Figure~\ref{fig:ids} gives an example.

The scheme is simple to compute.\label{sec:cost}
The near field is an ordinary attention pass over the last $\Lr$ keys, and the far field is a second pass that reads only the low-frequency bands of the keys, about $40$ to $50\%$ of the key dimensions, with values at full width, so the cache shrinks by up to 25\%.
Each key is stored once at position $0$, unrotated, the query is rotated to position $\Lr$, and the two passes are merged into one softmax through their log-sum-exp.
We implement both passes with dedicated kernels on top of FlashAttention-3 \citep{fa3}, so that, compared with plain attention over all keys, the smaller far field turns into a smaller cache and faster prefill and decoding (Section~\ref{sec:efficiency} and Appendix~\ref{app:engine}).
Since nothing in the scheme depends on the eventual sequence length, a prefix is computed in the same way whether the sequence reaches 100k or 4M tokens.

\subsection{Calibration}\label{sec:calibration}

Equations~\ref{eq:near} and~\ref{eq:far} fix the positions; the remaining problem is the attention distribution.
The far field holds $N(m) = m - \Lr - \ns$ keys at one phase, which at 1M tokens is between 36 and 315 times more keys than any far field our models saw in training.
Each background key receives little attention, but together they drain mass from the near field and from the far key that actually matches \citep[see also][]{frayed}.
Calibration lowers the background and leaves the near field unchanged.

\textbf{The sink as a reference level.}
A retrieval head that finds nothing relevant falls back on the sinks: with the needle removed from a passkey prompt, the attention it carried moves to the first tokens rather than to the filler (Appendix~\ref{app:analysis}).
We therefore interpret the sink score as the level a head itself assigns to \emph{nothing here}: a key below it is background for this query, whereas a key above it is a candidate.
This yields a threshold for each query and head without training or calibration data:
\begin{equation}
    b(m) = \max_{n \le \ns} \hat{\ell}(m, n) .
    \label{eq:sink}
\end{equation}
Since sinks are scored at a trained phase, $b(m)$ remains in the trained regime at any length.

\textbf{Sink-pivoted scaling.}
We sharpen the far field around the sink level rather than around zero, by a strength $c$ that grows with the length of the sequence:
\begin{align}
    \tilde{\ell}(m, n) &= b(m) + \lambda(m) \big(\hat{\ell}(m, n) - b(m)\big) ,
    \label{eq:pivot} \\
    \lambda(m) &= 1 + c \Big( \max\!\big(1, \tfrac{\ln m}{\ln L}\big) - 1 \Big) .
    \label{eq:lambda}
\end{align}
A far key at the sink level keeps its score, keys below it are pushed down in proportion to their distance from it, and keys above it are raised.
Neither the near field nor the sinks are scaled, and $\lambda = 1$ within the window.
An offset $\delta$, selected with $c$ on a validation set (Section~\ref{sec:tuning}), moves the pivot from $b(m)$ to $b(m) - \delta\sqrt{d}$ and shifts every far logit by $\delta(\lambda(m) - 1)$ nats; $\delta = 0$ is the sink pivot, and a negative $\delta$ lowers the far field as a whole.
Since $\tilde{\ell} = \lambda \hat{\ell} + (1 - \lambda) b$, the far pass only scales its query by $\lambda(m)$ and adds a constant to its log-sum-exp.

\textbf{Choosing the offset.}
The offset need not be searched blindly.
Taken over all heads, the median gap between the sink and the highest-scoring far key is $+6.2$ nats on Llama-3-8B, which does not normalize queries and keys, $+1.3$ nats on Qwen3-8B, which does, and $-0.7$ nats on OLMo-2-7B (Table~\ref{tab:sinklevel} in Appendix~\ref{app:analysis}) -- the order in which the validation search places their offsets ($\delta = 2$, $0$ and $-2$), since a sink far above the far keys calls for a positive offset that lifts them and a sink below them for a negative one.
Measured on a single prompt without running a task, this statistic indicates the direction of the offset, and the search confirms it; estimating $\delta$ from it alone is left for future work.

%% file: sections/experiments.tex
\section{Experiments}\label{sec:experiments}

\subsection{Experimental Setup}\label{sec:setup}

\textbf{Models.}
We extend OLMo-2-7B-Instruct \citep{olmo2}, Llama-3-8B-Instruct \citep{llama3} and Qwen3-8B \citep{qwen3}, with training windows of 4k, 8k and 32k; the mixture-of-experts model Qwen3-235B-A22B \citep{qwen3} (32k training window); and two hybrids, Gemma-2-9B-it \citep{gemma2} (8k), whose global layers alternate with 4k sliding-window layers, and the base model Jet-Nemotron-4B \citep{jetnemotron} (32k), which attends to the whole context in 3 of its 36 layers and uses sliding-window and linear-attention layers \citep{gdn} in the others.
For the models with sliding-window or linear-attention layers, every method changes only the layers that attend to the whole context.
Llama-3.1-8B-Instruct \citep{llama31}, trained on a 128k window, serves as a reference.

\textbf{Baselines and hyperparameters.}\label{sec:tuning}
We compare with seven training-free methods, YaRN \citep{yarn}, NTK-Dynamic \citep{ntkdynamic}, Self-Extend \citep{selfextend}, DPE \citep{dpe}, Jet-Long \citep{jetlong}, ReRoPE \citep{rerope} and DCA \citep{dca}, all run in our engine with exact attention (Appendix~\ref{app:engine}).
No hyperparameter is chosen on a test benchmark.
For each pair of model and method with a published setting, by the authors of the method or in a later paper, we use that setting.
Otherwise, we tune them, and \ours{}, on a validation set of 900 prompts of 128k tokens: 650 RULER prompts generated with another random seed, and 250 questions in the style of LongMemEval, each copying the structure of a real item but with new content, kept only if it can be answered from its evidence and not without it.
A setting scores the mean of RULER and the accuracy on those questions, and a cross search changes one hyperparameter at a time until the best setting no longer changes (Appendix~\ref{app:tuning}).

\textbf{Benchmarks.}
Our seven long-context benchmarks are LongMemEval \citep[LME;][]{lme}, RULER \citep{ruler}, LongBench v1 \citep{longbench} and v2 \citep{longbench2}, InfiniteBench \citep{infinitebench} and HELMET \citep{helmet} at 128k, and PG-19 \citep{pg19}, with perplexity between 512k and 1M tokens.
Beyond 128k, we use PG-19 streams of up to 4M tokens and three needle-in-a-haystack (NIAH) tests: NIAH (passkey) \citep{passkey}, NIAH (4 needles) as in DPE, and our NIAH (4 needles, hint); five short tasks check the models within their windows (Appendix~\ref{app:details}).

\subsection{How Far Can a Model Be Extended?}\label{sec:multiplier}

\textbf{NIAH (passkey).}
\ours{} answers all samples up to 4M tokens for all six models (Figure~\ref{fig:passkey}), i.e., up to $1024\times$ the training window for OLMo-2-7B and $512\times$ for Llama-3-8B. It is the only method we consider that works at this length for Llama-3-8B, where UltraLong \citep{ultralong} needs training on long contexts to reach 4M.
For the other five models, ReRoPE also reaches 4M, whereas the remaining baselines stop at shorter lengths: a single needle in repeated filler text does not separate the methods that keep their phases within the trained range, so we turn to a harder test.

\textbf{NIAH (4 needles).}
With four needles hidden in essays, \ours{} has the highest pass rate at the longest lengths for four of the six models (Figure~\ref{fig:retrieval}).
For Llama-3-8B, it passes 90\% and 85\% of the items at 256k and 512k, whereas the baselines drop to 0\% from 256k onward; for Qwen3-8B, 80\% at 256k against 45\% for the best baselines, and 45\% and 25\% at 512k and 1M against 15\% and 5\% for ReRoPE.
For Qwen3-235B-A22B, ReRoPE keeps pace up to 512k and only \ours{} fits on our GPUs at 1M, where it passes half of the items; for OLMo-2-7B, ReRoPE leads up to 32k and \ours{} from 64k onward.
The exceptions are Gemma-2-9B, where \ours{} drops to 0\% at 128k and DCA still passes 15\%, and Jet-4B, where ReRoPE passes slightly more items at 256k and 512k.

\textbf{A clearer prompt.}
Many failures on this test are not retrieval failures: the essays contain numbers of their own, which the models report as needles, so we add one sentence that states the format of the needle sentences (Appendix~\ref{app:prompts}).
With this hint, \ours{} passes all items at 1M for Qwen3-235B-A22B and 80\% for Qwen3-8B (50\% for ReRoPE), and from 512k onward it passes at least as many items as the best baseline for every model (Appendix Figure~\ref{fig:retrieval_full}).

\begin{figure}[t]
\centering
\includegraphics[width=\columnwidth]{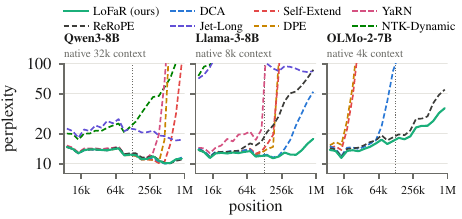}
\caption{\textbf{\ours{} keeps perplexity low far beyond the window.} One PG-19 stream of 1M tokens; \ours{} solid, baselines dashed; the axis is cut at 100, the dotted line marks 128k.}
\label{fig:ppl}
\end{figure}

\textbf{Perplexity.}
On PG-19, the perplexity of \ours{} stays low up to 1M tokens and grows slowly up to 4M (Figure~\ref{fig:ppl}).
Between 512k and 1M, it is the lowest for Llama-3-8B, OLMo-2-7B and Gemma-2-9B and within 0.5 of the tuned ReRoPE for the other three models, whereas several baselines calibrated for 128k reach values in the hundreds or more.

\subsection{Benchmarks at 128k}\label{sec:bench}
\begin{table*}[t]
\caption{\textbf{\ours{} has the best average rank for five of the six models, tied for one.} Six benchmarks at 128k (percent) and PG-19 perplexity between 512k and 1M (lower is better); LB1 and LB2: LongBench v1 and v2; HMT: HELMET; in parentheses: rank among the eight methods; Rank: mean of the seven ranks and its place (crowns: top three); bold: best; HELMET$^*$: first 40 test items per dataset; Llama-3.1-8B, trained on 128k, for reference.}
\label{tab:long}
\centering
\small
\resizebox{\textwidth}{!}{\input{tables/long_main}}
\end{table*}

Averaged over the seven benchmarks of Table~\ref{tab:long}, \ours{} ranks first for five of the six models, for Qwen3-235B-A22B together with Self-Extend (3.14), and second, behind ReRoPE, for Jet-4B.
On the five short tasks, all methods except YaRN stay within 0.4 points of the unmodified models (Appendix~\ref{app:details}).

\textbf{Where the margins are.}
The margin grows with the extension factor: for OLMo-2-7B ($32\times$), \ours{} leads on six of the seven benchmarks, and for Llama-3-8B ($16\times$) it scores 37.6 on LME against at most 14.4 for the baselines, many of which answer that the conversation contains no such information.
At $4\times$ the window the methods lie closer together: for Qwen3-8B, \ours{} leads on LME and shares the lead on RULER but ranks last on LongBench v2, where all methods lie between 29.8 and 35.2, and for Qwen3-235B-A22B, Jet-Long leads on RULER and both versions of LongBench.
Among the models with sliding-window and linear-attention layers, \ours{} leads on LME, RULER and PG-19 for Gemma-2-9B ($16\times$), whereas for Jet-4B ($4\times$) ReRoPE ranks first on average (2.29 versus 2.57).

\subsection{Comparison with a Model Trained on a 128k Window}\label{sec:native}

Llama-3.1-8B was trained on a 128k window, 16 times that of Llama-3-8B.
With \ours{}, Llama-3-8B matches it on LongBench v2 (28.4 versus 28.0) and comes close on LongBench v1 (46.2 versus 49.5), while a gap remains on LME, RULER and InfiniteBench (Appendix~\ref{app:details}), so a model trained on a short window already has much of the ability needed for long contexts.

\subsection{Efficiency}\label{sec:efficiency}

The baselines attend over all dimensions of all keys, and several of them add tables or passes, whereas the far pass of \ours{} reads only the low-frequency bands.
Measured with the same engine (Appendix~\ref{app:engine}), it is the only method we consider that is faster than the unmodified model (Figure~\ref{fig:teaser}): at 128k it stores 22--24\% fewer keys and values, and its prefill and decoding are 10--12\% and 11--20\% faster, whereas the baselines are as slow or slower (Appendix~\ref{app:details}).

\section{Ablation Study}\label{sec:ablation}

Table~\ref{tab:ablation} changes one part of \ours{} at a time on the validation set.

\textbf{Dropping the far high- and mid-frequency bands.}
Section~\ref{sec:remove} found that removing these bands of far keys does not change the scores we evaluate within the training window.
Keeping them, at their true distances or at the distance $\Lr$ as ReRoPE does, lowers the score for both models by 4.7 to 11.3 points; dropping them from the tuned ReRoPE leaves its score unchanged for Qwen3-8B and raises it by 4.5 points for Llama-3-8B.

\textbf{Pivoting at the sink.}
We compare the sink pivot with two ways of sharpening around zero.
Scaling the whole row, as in LogN scaling \citep{logn}, also sharpens the near field, so that a larger $c$ improves one benchmark at the expense of the other: for Qwen3-8B, LME rises from 34.7 to 37.3 between $c = 2$ and $c = 3$, whereas RULER falls from 78.8 to 73.5.
Scaling only the far field around zero lifts it as a whole relative to the near one, and for Qwen3-8B LME drops to 0.0 at $c = 3$.
The sink pivot instead lowers the background below the sink level and lifts the candidates above it, and it scores best at every $c$ for both models (Appendix Table~\ref{tab:calib}); without any calibration, the score drops from 61.4 to 49.6 for Qwen3-8B and from 47.2 to 29.8 for Llama-3-8B.

\textbf{Position of the far field.}
Random distances beyond the edge of the near field barely change perplexity and passkey accuracy, so the model does not use these phases to locate a far key, whereas placing all far keys at the position of the query raises perplexity, since the far text then competes with the near field, and a distance ahead of the query, outside the trained range, severely degrades the model (Appendix Table~\ref{tab:slowpos}).
The edge of the near field is thus the closest position that still marks the keys as far.

\begin{table}[htbp]
\caption{\textbf{Each part of \ours{} helps for both models.} Validation scores (Score: mean of RULER and LME); the alternative pivots at their best $c$ (Appendix Table~\ref{tab:calib}).}
\label{tab:ablation}
\resizebox{\columnwidth}{!}{\input{tables/ablation}}
\end{table}

%% file: tables/long_main.tex
\setlength{\tabcolsep}{1pt}\setlength{\aboverulesep}{0pt}\setlength{\belowrulesep}{0pt}
\renewcommand{\rk}[1]{{\scriptsize\textcolor{rankink}{(#1)}}}
\renewcommand{\rkc}[2]{{\scriptsize\textcolor{rankink}{(#2)}\hspace{1.2pt}\textcolor{#1}{\faCrown}}}
\begin{tabular}{@{}l *{7}{r@{}l} | r@{}l @{\;} *{7}{r@{}l} | r@{}l@{}}
\toprule
\rule{0pt}{2.4ex}\rule[-0.9ex]{0pt}{0pt} & \multicolumn{16}{c}{\emph{OLMo-2-7B}, native 4k context} & \multicolumn{16}{c}{\emph{Llama-3-8B}, native 8k context} \\
\cmidrule(lr){2-17} \cmidrule(l){18-33}
\rule{0pt}{2.4ex}\rule[-0.9ex]{0pt}{0pt}Method & \multicolumn{2}{c}{LME} & \multicolumn{2}{c}{RULER} & \multicolumn{2}{c}{LB1} & \multicolumn{2}{c}{LB2} & \multicolumn{2}{c}{IB} & \multicolumn{2}{c}{HMT} & \multicolumn{2}{c|}{PG19} & \multicolumn{2}{c}{Rank} & \multicolumn{2}{c}{LME} & \multicolumn{2}{c}{RULER} & \multicolumn{2}{c}{LB1} & \multicolumn{2}{c}{LB2} & \multicolumn{2}{c}{IB} & \multicolumn{2}{c}{HMT} & \multicolumn{2}{c|}{PG19} & \multicolumn{2}{c}{Rank} \\
\midrule
\rule{0pt}{2.4ex}YaRN & 6.0 & \rk{3} & 0.6 & \rk{5} & 6.9 & \rk{8} & 0.0 & \rk{7} & 0.4 & \rk{7} & 0.8 & \rk{6} & 9.4k & \rk{8} & 6.29 & \rk{8} & 7.8 & \rk{7} & 14.3 & \rk{8} & 41.2 & \rk{8} & 24.9 & \rk{7} & 13.2 & \rk{5} & 17.6 & \rk{7} & 59.1k & \rk{8} & 7.14 & \rk{8} \\
NTK-Dynamic & 1.8 & \rk{4} & 0.0 & \rk{7} & 23.2 & \rk{7} & 0.0 & \rk{7} & 0.0 & \rk{8} & 1.5 & \rk{4} & 1.1k & \rk{5} & 6.00 & \rk{6} & 8.8 & \rk{5} & 16.1 & \rk{7} & 45.4 & \rk{6} & 21.5 & \rk{8} & 7.0 & \rk{8} & 16.3 & \rk{8} & 568 & \rk{5} & 6.71 & \rk{7} \\
Self-Extend & 0.2 & \rk{5} & 0.3 & \rk{6} & 33.5 & \rk{4} & 3.6 & \rk{4} & 2.1 & \rk{5} & 0.3 & \rk{7} & 2.9k & \rk{7} & 5.43 & \rk{5} & 14.4 & \rk{2} & 58.1 & \rk{2} & \textbf{46.8} & \rk{1} & 27.2 & \rk{6} & 12.4 & \rk{6} & 30.7 & \rk{3} & 11.5k & \rk{7} & 3.86 & \rk{4} \\
DPE & 0.0 & \rk{7} & 0.0 & \rk{7} & 32.2 & \rk{5} & 3.0 & \rk{6} & 2.6 & \rk{4} & 0.3 & \rk{7} & 2.8k & \rk{6} & 6.00 & \rk{6} & 13.2 & \rk{3} & \textbf{60.3} & \rk{1} & 46.2 & \rk{3} & 27.4 & \rk{5} & 15.4 & \rk{4} & 30.7 & \rk{3} & 11.0k & \rk{6} & 3.57 & \rks{2} \\
Jet-Long & 0.2 & \rk{5} & 1.4 & \rk{4} & 29.9 & \rk{6} & 3.6 & \rk{4} & 1.9 & \rk{6} & 1.3 & \rk{5} & 628 & \rk{3} & 4.71 & \rk{4} & 8.4 & \rk{6} & 50.3 & \rk{5} & 46.3 & \rk{2} & 28.0 & \rk{3} & 18.6 & \rk{3} & 29.7 & \rk{5} & 83.7 & \rk{4} & 4.00 & \rk{5} \\
ReRoPE & \textbf{35.6} & \rk{1} & 47.3 & \rk{2} & 39.3 & \rk{2} & 24.3 & \rk{2} & 18.1 & \rk{2} & 27.1 & \rk{2} & 48.9 & \rk{2} & 1.86 & \rks{2} & 6.6 & \rk{8} & 51.6 & \rk{4} & 46.1 & \rk{5} & \textbf{28.6} & \rk{1} & 9.2 & \rk{7} & 29.3 & \rk{6} & 74.5 & \rk{3} & 4.86 & \rk{6} \\
DCA & 0.0 & \rk{7} & 12.4 & \rk{3} & 37.8 & \rk{3} & 8.3 & \rk{3} & 5.5 & \rk{3} & 4.0 & \rk{3} & 670 & \rk{4} & 3.71 & \rkb{3} & 13.2 & \rk{3} & 46.6 & \rk{6} & 44.7 & \rk{7} & 28.0 & \rk{3} & 25.9 & \rk{2} & 31.5 & \rk{2} & 43.1 & \rk{2} & 3.57 & \rks{2} \\
\rule[-0.9ex]{0pt}{0pt}\textbf{\ours{} (ours)} & 35.0 & \rk{2} & \textbf{52.5} & \rk{1} & \textbf{40.2} & \rk{1} & \textbf{26.0} & \rk{1} & \textbf{22.5} & \rk{1} & \textbf{33.6} & \rk{1} & \textbf{32.1} & \rk{1} & \textbf{1.14} & \rkg{1} & \textbf{37.6} & \rk{1} & 55.9 & \rk{3} & 46.2 & \rk{3} & 28.4 & \rk{2} & \textbf{27.3} & \rk{1} & \textbf{38.2} & \rk{1} & \textbf{16.0} & \rk{1} & \textbf{1.71} & \rkg{1} \\
\midrule
\rule{0pt}{2.4ex}\rule[-0.9ex]{0pt}{0pt} & \multicolumn{16}{c}{\emph{Gemma-2-9B}, native 8k context} & \multicolumn{16}{c}{\emph{Jet-Nemotron-4B}, native 32k context} \\
\cmidrule(lr){2-17} \cmidrule(l){18-33}
\rule{0pt}{2.4ex}\rule[-0.9ex]{0pt}{0pt}Method & \multicolumn{2}{c}{LME} & \multicolumn{2}{c}{RULER} & \multicolumn{2}{c}{LB1} & \multicolumn{2}{c}{LB2} & \multicolumn{2}{c}{IB} & \multicolumn{2}{c}{HMT} & \multicolumn{2}{c|}{PG19} & \multicolumn{2}{c}{Rank} & \multicolumn{2}{c}{LME} & \multicolumn{2}{c}{RULER} & \multicolumn{2}{c}{LB1} & \multicolumn{2}{c}{LB2} & \multicolumn{2}{c}{IB} & \multicolumn{2}{c}{HMT} & \multicolumn{2}{c|}{PG19} & \multicolumn{2}{c}{Rank} \\
\midrule
\rule{0pt}{2.4ex}YaRN & 16.2 & \rk{4} & 15.9 & \rk{6} & 42.4 & \rk{8} & 25.6 & \rk{6} & 26.1 & \rk{2} & 24.3 & \rk{2} & 256 & \rk{7} & 5.00 & \rk{5} & 19.2 & \rk{3} & 37.8 & \rk{3} & 37.7 & \rk{2} & 28.2 & \rk{3} & 26.2 & \rk{4} & 22.2 & \rk{8} & 10.7 & \rk{8} & 4.43 & \rk{5} \\
NTK-Dynamic & 9.2 & \rk{7} & 8.9 & \rk{7} & 43.3 & \rk{5} & \textbf{28.0} & \rk{1} & 19.6 & \rk{7} & 14.2 & \rk{7} & 25.4 & \rk{5} & 5.57 & \rk{7} & 15.0 & \rk{6} & 29.3 & \rk{6} & 37.4 & \rk{4} & 27.6 & \rk{7} & 25.8 & \rk{5} & 22.9 & \rk{6} & 9.4 & \rk{3} & 5.29 & \rk{6} \\
Self-Extend & 15.6 & \rk{5} & 27.3 & \rk{3} & 43.0 & \rk{6} & 25.8 & \rk{5} & 25.3 & \rk{4} & 23.2 & \rk{4} & 325 & \rk{8} & 5.00 & \rk{5} & 14.4 & \rk{7} & 28.5 & \rk{8} & 36.1 & \rk{8} & 28.2 & \rk{3} & 24.9 & \rk{7} & 23.0 & \rk{5} & 10.6 & \rk{7} & 6.43 & \rk{8} \\
DPE & 4.8 & \rk{8} & 0.0 & \rk{8} & 42.8 & \rk{7} & 8.2 & \rk{8} & 0.1 & \rk{8} & 1.3 & \rk{8} & 207 & \rk{6} & 7.57 & \rk{8} & 14.2 & \rk{8} & 30.9 & \rk{5} & \textbf{37.8} & \rk{1} & 28.4 & \rk{2} & 26.6 & \rk{2} & 23.6 & \rk{3} & 9.7 & \rk{6} & 3.86 & \rkb{3} \\
Jet-Long & 14.8 & \rk{6} & 23.9 & \rk{5} & 46.4 & \rk{2} & 26.0 & \rk{3} & \textbf{26.6} & \rk{1} & 22.0 & \rk{5} & 16.2 & \rk{4} & 3.71 & \rkb{3} & 15.6 & \rk{5} & 29.0 & \rk{7} & 37.3 & \rk{5} & 27.2 & \rk{8} & 24.8 & \rk{8} & 22.9 & \rk{6} & 9.5 & \rk{4} & 6.14 & \rk{7} \\
ReRoPE & 27.2 & \rk{2} & 27.5 & \rk{2} & \textbf{46.5} & \rk{1} & 26.0 & \rk{3} & 25.2 & \rk{5} & 21.9 & \rk{6} & 13.9 & \rk{3} & 3.14 & \rks{2} & \textbf{23.8} & \rk{1} & 38.0 & \rk{2} & 37.0 & \rk{7} & \textbf{28.6} & \rk{1} & 26.4 & \rk{3} & \textbf{24.7} & \rk{1} & \textbf{9.1} & \rk{1} & \textbf{2.29} & \rkg{1} \\
DCA & 19.4 & \rk{3} & 24.3 & \rk{4} & 44.3 & \rk{4} & 25.2 & \rk{7} & 25.5 & \rk{3} & 23.6 & \rk{3} & 12.6 & \rk{2} & 3.71 & \rkb{3} & 17.6 & \rk{4} & 32.8 & \rk{4} & 37.3 & \rk{5} & 27.8 & \rk{5} & 25.0 & \rk{6} & 23.1 & \rk{4} & 9.3 & \rk{2} & 4.29 & \rk{4} \\
\rule[-0.9ex]{0pt}{0pt}\textbf{\ours{} (ours)} & \textbf{27.8} & \rk{1} & \textbf{38.8} & \rk{1} & 46.0 & \rk{3} & 27.2 & \rk{2} & 25.1 & \rk{6} & \textbf{25.8} & \rk{1} & \textbf{12.5} & \rk{1} & \textbf{2.14} & \rkg{1} & 20.2 & \rk{2} & \textbf{38.4} & \rk{1} & 37.5 & \rk{3} & 27.8 & \rk{5} & \textbf{26.9} & \rk{1} & \textbf{24.7} & \rk{1} & 9.6 & \rk{5} & 2.57 & \rks{2} \\
\midrule
\rule{0pt}{2.4ex}\rule[-0.9ex]{0pt}{0pt} & \multicolumn{16}{c}{\emph{Qwen3-8B}, native 32k context} & \multicolumn{16}{c}{\emph{Qwen3-235B-A22B}, native 32k context} \\
\cmidrule(lr){2-17} \cmidrule(l){18-33}
\rule{0pt}{2.4ex}\rule[-0.9ex]{0pt}{0pt}Method & \multicolumn{2}{c}{LME} & \multicolumn{2}{c}{RULER} & \multicolumn{2}{c}{LB1} & \multicolumn{2}{c}{LB2} & \multicolumn{2}{c}{IB} & \multicolumn{2}{c}{HMT} & \multicolumn{2}{c|}{PG19} & \multicolumn{2}{c}{Rank} & \multicolumn{2}{c}{LME} & \multicolumn{2}{c}{RULER} & \multicolumn{2}{c}{LB1} & \multicolumn{2}{c}{LB2} & \multicolumn{2}{c}{IB} & \multicolumn{2}{c}{HMT$^*$} & \multicolumn{2}{c|}{PG19} & \multicolumn{2}{c}{Rank} \\
\midrule
\rule{0pt}{2.4ex}YaRN & 47.2 & \rk{2} & 71.7 & \rk{7} & 48.5 & \rk{8} & \textbf{35.2} & \rk{1} & 27.8 & \rk{6} & 43.4 & \rk{6} & 954 & \rk{7} & 5.29 & \rk{6} & 55.2 & \rk{5} & 85.1 & \rk{3} & 51.3 & \rk{7} & 42.3 & \rk{3} & 32.5 & \rk{7} & 57.4 & \rk{3} & 175 & \rk{5} & 4.71 & \rk{5} \\
NTK-Dynamic & 42.0 & \rk{5} & 74.6 & \rk{5} & 49.3 & \rk{5} & 31.6 & \rk{6} & 25.7 & \rk{8} & 40.3 & \rk{7} & 111 & \rk{6} & 6.00 & \rk{8} & 50.6 & \rk{8} & 83.1 & \rk{5} & 51.7 & \rk{3} & 39.2 & \rk{8} & 31.9 & \rk{8} & 52.8 & \rk{8} & 1.7k & \rk{7} & 6.71 & \rk{8} \\
Self-Extend & 42.0 & \rk{5} & 79.5 & \rk{3} & 49.2 & \rk{7} & 31.6 & \rk{6} & \textbf{35.0} & \rk{1} & 46.8 & \rk{2} & 42.9 & \rk{5} & 4.14 & \rk{4} & \textbf{60.0} & \rk{1} & 86.7 & \rk{2} & 51.2 & \rk{8} & 41.7 & \rk{4} & 35.0 & \rk{2} & \textbf{59.5} & \rk{1} & 23.1 & \rk{4} & \textbf{3.14} & \rkg{1} \\
DPE & 43.2 & \rk{4} & 76.9 & \rk{4} & 49.3 & \rk{5} & 32.4 & \rk{4} & 31.1 & \rk{4} & 44.7 & \rk{4} & 1.1k & \rk{8} & 4.71 & \rk{5} & \textbf{60.0} & \rk{1} & 82.9 & \rk{6} & 51.4 & \rk{5} & 41.0 & \rk{7} & 34.0 & \rk{4} & 59.2 & \rk{2} & 715 & \rk{6} & 4.43 & \rk{4} \\
Jet-Long & 40.8 & \rk{7} & \textbf{79.9} & \rk{1} & 49.4 & \rk{4} & 32.6 & \rk{3} & 32.2 & \rk{3} & 45.8 & \rk{3} & 17.4 & \rk{4} & 3.57 & \rks{2} & 55.0 & \rk{6} & \textbf{87.9} & \rk{1} & \textbf{51.8} & \rk{1} & \textbf{44.1} & \rk{1} & 33.7 & \rk{5} & 56.0 & \rk{5} & 1.8k & \rk{8} & 3.86 & \rkb{3} \\
ReRoPE & 46.6 & \rk{3} & 73.0 & \rk{6} & \textbf{49.8} & \rk{1} & 33.6 & \rk{2} & 26.9 & \rk{7} & 43.7 & \rk{5} & \textbf{10.7} & \rk{1} & 3.57 & \rks{2} & 56.6 & \rk{4} & 79.6 & \rk{8} & 51.4 & \rk{5} & 41.2 & \rk{6} & 34.2 & \rk{3} & 54.9 & \rk{6} & \textbf{7.7} & \rk{1} & 4.71 & \rk{5} \\
DCA & 39.2 & \rk{8} & 69.4 & \rk{8} & 49.5 & \rk{3} & 31.8 & \rk{5} & 28.6 & \rk{5} & 39.7 & \rk{8} & 11.0 & \rk{3} & 5.71 & \rk{7} & 54.0 & \rk{7} & 82.5 & \rk{7} & \textbf{51.8} & \rk{1} & 43.1 & \rk{2} & 32.8 & \rk{6} & 53.7 & \rk{7} & 8.8 & \rk{3} & 4.71 & \rk{5} \\
\rule[-0.9ex]{0pt}{0pt}\textbf{\ours{} (ours)} & \textbf{47.4} & \rk{1} & \textbf{79.9} & \rk{1} & 49.6 & \rk{2} & 29.8 & \rk{8} & 32.8 & \rk{2} & \textbf{48.4} & \rk{1} & 10.9 & \rk{2} & \textbf{2.43} & \rkg{1} & 59.8 & \rk{3} & 83.5 & \rk{4} & 51.6 & \rk{4} & 41.7 & \rk{4} & \textbf{37.4} & \rk{1} & 56.1 & \rk{4} & 7.8 & \rk{2} & \textbf{3.14} & \rkg{1} \\
\midrule
\multicolumn{17}{@{}l}{\rule{0pt}{2.4ex}\rule[-0.9ex]{0pt}{0pt}\emph{Llama-3.1-8B, native 128k context} (for reference, not ranked)} & 48.6 & & 77.0 & & 49.5 & & 28.0 & & 38.1 & & -- & & -- & \multicolumn{1}{l}{} & -- & \\
\bottomrule
\end{tabular}

%% file: tables/ablation.tex
\setlength{\tabcolsep}{2pt}\begin{tabular}{@{}l ccc ccc@{}}
\toprule
 & \multicolumn{3}{c}{Qwen3-8B} & \multicolumn{3}{c}{Llama-3-8B} \\ \cmidrule(lr){2-4} \cmidrule(l){5-7}
 & Score & RULER & LME & Score & RULER & LME \\
\midrule
\textbf{\ours{} (ours)} & \textbf{61.4} & \textbf{80.1} & \textbf{42.7} & \textbf{47.2} & 59.8 & \textbf{34.7} \\
\midrule
\multicolumn{7}{@{}l}{\emph{Far high/mid bands kept}} \\
\quad at their true distances & 56.7 & 76.1 & 37.3 & 35.9 & 50.6 & 21.3 \\
\quad at $\Lr$, as in ReRoPE & 54.0 & 71.9 & 36.0 & 42.3 & 51.2 & 33.3 \\
\midrule
\multicolumn{7}{@{}l}{\emph{Calibration replaced by}} \\
\quad far field around zero & 52.5 & 78.3 & 26.7 & 44.9 & 59.1 & 30.7 \\
\quad whole row around zero & 56.7 & 78.8 & 34.7 & 43.7 & 56.7 & 30.7 \\
\quad no calibration & 49.6 & 73.9 & 25.3 & 29.8 & 55.5 & 4.0 \\
\midrule
ReRoPE (tuned) & 56.6 & 74.6 & 38.7 & 30.3 & 55.2 & 5.3 \\
\quad far high/mid dropped & 56.6 & 74.6 & 38.7 & 34.8 & \textbf{61.5} & 8.0 \\
\bottomrule
\end{tabular}

%% file: sections/related_main.tex
\section{Related Work}\label{sec:related}

\textbf{Extending RoPE without training.}
Existing training-free methods remap the positions that RoPE \citep{rope} sees at inference time: position interpolation \citep{pi,pialibi}, YaRN \citep{yarn} and NTK-aware scaling \citep{ntk,ntkdynamic} rescale the bands; Self-Extend \citep{selfextend}, DPE \citep{dpe} and Jet-Long \citep{jetlong} group distant tokens or dimensions; and ReRoPE \citep{rerope} and DCA \citep{dca} keep distant positions within the trained range.
All of these methods start from a remapping of positions.
In contrast, \ours{} starts from the role that a model assigns to each band: it treats the bands differently, removes the high- and mid-frequency bands from the far field, and calibrates the far field against the attention sinks.
Encodings that discount distant tokens, such as ALiBi \citep{alibi} and xPos \citep{xpos}, remain stable at long range largely because far tokens fade, whereas LongRoPE \citep{longrope} and related encodings \citep{frayed,imagrope} require training.

\textbf{Streaming, retrieval and extrapolation.}
StreamingLLM \citep{streamingllm}, LM-Infinite \citep{lminfinite} and InfLLM \citep{infllm} restrict a model to the near tokens, and DuoAttention \citep{duoattention} shows that only some heads need the whole context \citep[see also][]{retrievalhead,razor}.
We adopt this division between language modeling and retrieval and carry it from the level of heads down to the bands of RoPE.
Analyses of why RoPE fails to extrapolate point to the low-frequency bands and to the sinks \citep{ropescaling,ropebase,roundandround,frayed}; our analysis, with a position-only attention inspired by \citet{staticattn}, complements them by showing what each band is used for (Appendix~\ref{app:related} gives more detail).

%% file: sections/limitations.tex
\section{Conclusion and Future Work}\label{sec:conclusion}

We analyzed how LLMs use the bands of RoPE at different distances: for near tokens, the high- and mid-frequency bands act mainly as a positional bias and the low-frequency bands carry content, whereas far tokens are retrieved mainly through the content of their low-frequency bands, and a retrieval head that finds no match falls back on the attention sinks.
To test these findings, we proposed the position encoding \ours{}, whose results support the analysis: without training, it ranks first on average on five of six models (tied on one), extends NIAH (passkey) up to $1024\times$ the training window, and reduces memory and computation time.
The analysis also suggests designs to train from the start: a static positional bias in some heads, and attention to distant tokens without the high- and mid-frequency bands.

\textbf{Limitations.}
We compare \ours{} only with training-free methods, not with methods that train on long contexts, and with our compute the search could not be exhaustive, so better settings may exist.

%% file: contributions.tex
Yintao Tai proposed the removal, random-phase and position-only attention
interventions and carried out the analysis, derived the closed form for the
distance profile of static attention heads, designed \ours{} and ran its
experiments, and wrote the paper.
Weixian Waylon Li designed the comparison between position-only attention and static
attention and the comparison between \ours{} and the baselines, ran those
experiments, and edited the paper.
Antonio Vergari and Frank Keller supervised the project jointly.

%% file: acknowledgements.tex
This research was funded in part by the UKRI AI Centre for Doctoral Training in
Responsible and Trustworthy in-the-world Natural Language Processing
(EP/Y030656/1).
Antonio Vergari was supported by the ``UNREAL: Unified Reasoning Layer for
Trustworthy ML'' project (EP/Y023838/1) selected by the ERC and funded by UKRI
EPSRC.
Frank Keller was supported by SOFAIR: Science of Fundamental AI Research Lab,
UKRI grant UKRI5028.
This work was also supported by the Edinburgh International Data Facility (EIDF)
and the Data-Driven Innovation Programme at the University of Edinburgh, and it
used the compute clusters of the School of Informatics, University of Edinburgh.

%% file: sections/impact.tex
\section*{Impact Statement}

This paper presents a training-free method that extends the context of existing language models; it trains no new model, and we release no data or models beyond our code.
Since the method needs no training and, in our measurements, less memory and less computation time than the unmodified model, it can lower the cost of long-context inference.
A longer context benefits any application of the models to which the method is applied, whether beneficial or harmful, and we see no specific new risk beyond those of the underlying models.

%% file: sections/related.tex
\section{Extended Related Work}\label{app:related}

\paragraph{Extending RoPE without training.}
All baselines of this paper modify the positions that RoPE \citep{rope} receives at inference.
Position interpolation slows all bands by a constant factor \citep{pi,pialibi}.
YaRN \citep{yarn} interpolates the low-frequency bands, keeps the high-frequency ones and adds a temperature, whereas NTK-aware scaling \citep{ntk} raises the base instead, and its dynamic variant \citep{ntkdynamic} recomputes the base from the length of the current sequence.
Self-Extend \citep{selfextend} keeps exact positions within a window and groups distant tokens, DPE \citep{dpe} scales groups of dimensions separately, and Jet-Long \citep{jetlong} derives the group size from the current length.
All of them depend on a target length or on the length of the input.
ReRoPE \citep{rerope} and DCA \citep{dca} do not: they keep the positions of distant tokens within the trained range, ReRoPE by capping the relative distance and DCA by reusing positions across chunks.
Nevertheless, all of these methods start from a remapping of positions.
\ours{}, in contrast, does not start from a map of positions but from the question of what a model uses each band for (Section~\ref{sec:analysis}), and its design follows from the answer: the bands are treated differently, the high-frequency ones are removed from the far field altogether, and the far field is calibrated against the attention sinks, which none of the methods above does.

\paragraph{Other position encodings.}
Several encodings discount distant tokens by design.
ALiBi \citep{alibi} adds a linear distance penalty to the scores, and xPos \citep{xpos} adds an exponential decay to RoPE.
Such a decay keeps a model stable beyond its training length, but largely because distant tokens fade: the model behaves more like a streaming model, which impedes long-range retrieval.
In contrast, \ours{} keeps the far tokens at full strength and removes only their position.
LongRoPE \citep{longrope} searches for scaling factors and fine-tunes with them, while RoPE-ID \citep{frayed} and RoPE++ \citep{imagrope} change the encoding and pre-train from scratch.
All of these require training, which \ours{} avoids.

\paragraph{Streaming and retrieval.}
Another line of work restricts a model to near tokens.
StreamingLLM \citep{streamingllm} keeps a sliding window and a few initial tokens, LM-Infinite \citep{lminfinite} bounds the distances that attention observes, and InfLLM \citep{infllm} adds retrieved memory units to a local window.
DuoAttention \citep{duoattention} shows that only some heads require the whole context and that the others can operate on recent tokens and sinks \citep[see also][]{retrievalhead,razor}.
Gated DeltaNet \citep[GDN;][]{gdn} replaces attention with a decaying recurrent state; it extrapolates well for the same reason as the encodings above, and models built on it retain self-attention layers for retrieval.
We adopt the split between language modeling and retrieval from this line of work and move it from heads and architectures down to the bands of RoPE, so that a single model serves both roles far beyond its training length.
\citet{staticattn} show that the attention patterns of some heads vary little across inputs and can be replaced, during training, by fixed patterns of absolute position and relative distance; our position-only attention applies this idea to single groups of bands of a trained model, to separate the position that a group provides from its content.

\paragraph{Why RoPE fails to extrapolate.}
\citet{ropescaling} relate extrapolation to the dimensions whose period exceeds the training length, and \citet{ropebase} link the base of RoPE to the context length that a model can use.
\citet{roundandround} find that models place most of the norm of queries and keys on the low-frequency bands, which carry semantic content, argue that these channels cannot remain robust over long contexts, and propose p-RoPE, which leaves the lowest frequencies unrotated; recent models keep unrotated dimensions as well, Gemma~4 with p-RoPE in its global layers \citep{gemma4} and Qwen3.5 by rotating only a quarter of the dimensions \citep{qwen35}.
\citet{frayed} attribute part of the failure to the loss of sink tokens.
Our analysis complements these studies by showing what the model uses each band for, and our method turns the sinks into a calibration reference.

%% file: sections/appendix.tex
\section{Multi-Head and Grouped-Query Attention}\label{app:heads}

The main text states all formulas for a single head.
In multi-head attention \citep[MHA;][]{transformer}, each layer has $H$ heads with separate queries, keys and values $\mathbf{q} ^{h}_m$, $\mathbf{k} ^{h}_n$ and $\mathbf{v}^{h}_n$ in $\mathbb{R}^d$, and Equations~\ref{eq:rope} and~\ref{eq:attn} apply to every head:
\begin{align}
    \ell^{h}(m, n) &= \Real \Big[ \sum_{j} \mathbf{q} _{m}^{h, j}\, \overline{\mathbf{k} _{n}^{h, j}}\; e^{i (m - n)\theta_j} \Big], \label{eq:mha} \\
    \mathbf{o}_m &= \mathbf{W}_{\mathrm{O}} \Big[ \sum_{n \le m} a^{h}(m, n)\, \mathbf{v}^{h}_n \Big]_{h = 1}^{H} , \label{eq:mhaout}
\end{align}
where $a^{h}$ is the softmax of $\ell^{h} / \sqrt{d}$ over the keys $n \le m$, the brackets concatenate the heads, and $\mathbf{W}_{\mathrm{O}}$ is the output projection.
All heads share the frequencies $\theta_j$.
Grouped-query attention \citep[GQA;][]{gqa} retains $H$ query heads but uses only $G < H$ key-value heads, and query head $h$ attends to the keys and values of group $g(h) = \lceil h G / H \rceil$:
\begin{equation}
    \ell^{h}(m, n) = \Real \Big[ \sum_{j} \mathbf{q} _{m}^{h, j}\, \overline{\mathbf{k} _{n}^{g(h), j}}\; e^{i (m - n)\theta_j} \Big],
    \label{eq:gqa}
\end{equation}
with $\mathbf{V}^{g(h)}_n$ replacing $\mathbf{V}^{h}_n$ in Equation~\ref{eq:mhaout}.
MHA is the special case $G = H$.
OLMo-2-7B uses MHA, whereas Llama-3-8B and the two Qwen3 models use GQA.
For the models that normalize queries and keys before RoPE (the Qwen3 models and OLMo-2-7B), $\mathbf{q} $ and $\mathbf{k} $ denote the normalized vectors.

\ours{} is applied to each query head separately.
Specifically, the scores of Equations~\ref{eq:near} and~\ref{eq:far} use $\mathbf{q} ^{h}$ and $\mathbf{k} ^{g(h)}$, and the sink level of Equation~\ref{eq:sink} and the pivot of Equation~\ref{eq:pivot} are computed per query head, i.e., $b^{h}(m) = \max_{n \le \js} \hat{\ell}^{h}(m, n)$.
In contrast, the factor $\lambda(m)$ of Equation~\ref{eq:lambda} depends only on the position and is shared by all heads and layers.
The far pass stores the low-frequency bands of the keys once per key-value head; with GQA, the $H / G$ query heads of a group thus read the same stored keys.

\section{Validation Data and Hyperparameter Search}\label{app:tuning}

\paragraph{Validation set.}
The validation set consists of 900 prompts of 128k tokens in two parts.
The first part contains 650 RULER prompts, 50 for each of the 13 tasks, generated by the RULER scripts with a different random seed; the question-answering tasks, which draw their questions in a fixed order, start after the last question of the test set.
The second part contains 250 questions in the style of LongMemEval-S.
Each of them replicates the structure of one real item, i.e., the question type, the number, dates and lengths of the evidence sessions and their positions in the history, whereas its content was written from scratch by a language model (Claude Opus 5.5) that never saw the real item.
A second, independent pass answered every question once from its evidence sessions alone and once without any history, and we kept a question only if the first answer matched the gold answer and the second did not.
The filler sessions come from the LongMemEval-S pool, excluding the sessions that are evidence for a real question.
The score of a setting is the mean of the RULER average over tasks and the accuracy on these questions, judged by GPT-4o with one generic prompt for every question type, under which a refusal is always wrong.

\paragraph{Search.}
A first pass uses a fixed subset of 270 prompts: 15 per RULER task and 75 questions, stratified by question type.
On this subset, the difference between two settings has a standard deviation of about 1.6 points relative to the whole set; therefore, every setting within 1 point of the best is run again on all 900 prompts.
The search itself is a \emph{cross search}: starting from a default setting, we change one hyperparameter at a time by one step in either direction and score all resulting settings on the subset; we then move to the best setting and repeat while the best setting changes or lies on the edge of the range tried.
A step doubles or halves a length ($\Lr$, a window, a chunk), moves the first low-frequency band by one, changes $c$ by one, or changes $\delta$ such that the far field shifts by 0.6 nats at 128k.
$\Lr$ is kept below the half period of the first low-frequency band.
If every setting of a round scores below 1 point, the method counts as failed on that model and keeps its default setting.
For \ours{}, we first search $\Lr$ and the first low-frequency band $\js$ with $c = 1$ and $\delta = 0$ (with $c = 2$ and $\delta = -2$ on OLMo-2-7B, where this calibration fails on the validation set), and subsequently $c$ and $\delta$; the number of sink tokens is $\js = 128$ throughout.
For the baselines, we adopt any setting that has been published for a model, by the authors of the method or by a later paper; this covers all baselines on Llama-3-8B and most of them on Qwen3-8B.
On Qwen3-235B-A22B, DPE uses the setting found on Qwen3-8B.
On Gemma-2-9B, every setting of DPE that we searched scores 0 on the validation set, and we therefore keep its default.
YaRN and NTK-Dynamic derive their scaling factor from the target length of 128k.
We tune every remaining combination with the same cross search and under the same rules as \ours{}.
We reimplemented all methods with exact attention and verified them against the official code or, for Jet-Long, a brute-force reference.
Table~\ref{tab:settings} lists the setting of every method and its source.

\begin{table*}[h]
\caption{Settings of all methods. S: our validation search; P: published for this model (Jet-Long on Llama-3-8B: for its base model); D: default, as no searched setting scored above 1 point; no mark: default. YaRN, NTK-Dynamic and the DCA temperature use the target length of 128k (no DCA temperature on Qwen3, as in its code); on Gemma-2-9B, $\js$ counts the bands of head dimension 256.}
\label{tab:settings}
\centering
\small
\resizebox{\textwidth}{!}{%
\begin{tabular}{@{}l llll@{}}
\toprule
Method & OLMo-2-7B & Llama-3-8B & Qwen3-8B & Qwen3-235B-A22B \\
\midrule
\textbf{\ours{} (ours)} & $\Lr$ 768, $\js$ 32, $c$ 2, $\delta$ $-2$ (S) & $\Lr$ 1024, $\js$ 32, $c$ 1, $\delta$ 2 (S) & $\Lr$ 4096, $\js$ 36, $c$ 2, $\delta$ 0 (S) & $\Lr$ 4096, $\js$ 35, $c$ 3, $\delta$ 0 (S) \\
YaRN & factor 32 & factor 16 & factor 4 & factor 4 \\
NTK-Dynamic & factor 32 & factor 16 & factor 4 & factor 4 \\
Self-Extend & window 1024, group 64 (D) & window 1024, group 32 (P) & window 1024, group 8 (P) & window 1024, group 8 (S) \\
DPE & paper scales, all dimensions (D) & released dimensions and scales (P) & window 2048, all dimensions, scales 2, 64, 4, 8, 8, 8, 4, 16 (S) & as on Qwen3-8B \\
Jet-Long & $w_0$ 2048 (D) & $w_0$ 2048 (P) & $w_0$ 2048 (P) & $w_0$ 512 (S) \\
ReRoPE & window 512, log-$n$ base 4096 (S) & window 2048 (P) & window 8192, log-$n$ base 8192 (S) & window 4096, log-$n$ base 16384 (S) \\
DCA & chunk 3072, local 2048 (S) & chunk 6144, local 1024 (P) & chunk 24576, local 2048 (P) & chunk 24576, local 2048 \\
\bottomrule
\end{tabular}}

\vspace{6pt}
\resizebox{0.62\textwidth}{!}{%
\begin{tabular}{@{}l ll@{}}
\toprule
Method & Gemma-2-9B & Jet-4B \\
\midrule
\textbf{\ours{} (ours)} & $\Lr$ 4096, $\js$ 100, $c$ 5, $\delta$ 0 (S) & $\Lr$ 8192, $\js$ 37, $c$ 3, $\delta$ 0 (S) \\
YaRN & factor 16 & factor 4 \\
NTK-Dynamic & factor 16 & factor 4 \\
Self-Extend & window 1024, group 32 (D) & window 256, group 4 (S) \\
DPE & paper scales, all dimensions (D) & window 2048, all dimensions, scales 1, 64, 4, 8, 8, 8, 16, 16 (S) \\
Jet-Long & $w_0$ 2048 (D) & $w_0$ 1024 (S) \\
ReRoPE & window 4096, log-$n$ base 4096 (S) & window 8192, log-$n$ base 2048 (S) \\
DCA & chunk 6144, local 256 (S) & chunk 24576, local 128 (S) \\
\bottomrule
\end{tabular}}
\end{table*}

\section{Prompts of NIAH (4 needles)}\label{app:prompts}

The prompt of NIAH (4 needles) begins with ``There is an important info hidden inside a lot of irrelevant text. Find it and memorize them. I will quiz you about the important information there.'', followed by the essays containing the four needles, each of the form ``One of the magic number is: \textit{number}.'', and by the question ``What are the magic numbers mentioned in the provided text?''.
The model's answer begins after the prefix ``The numbers are''.
NIAH (4 needles, hint) appends one sentence to the question: ``The magic numbers appear only in sentences of the form `One of the magic number is: \textit{number}.'; ignore any other numbers in the text.''

\section{Details of the Analysis}\label{app:analysis}

\paragraph{Models and fields (Sections~\ref{sec:remove} and~\ref{sec:content}).}
All interventions run on the unmodified models within their training windows, so that every phase is one seen in training and no part of \ours{} is involved.
We use Llama-3-8B at 8k tokens ($\Lr = 1{,}536$, low-frequency bands from $\js = 33$) and Qwen3-8B at 32k ($\Lr = 8{,}192$, $\js = 38$), i.e., at their full windows, and the two hybrids of our comparisons, Jet-4B at 32k with $\Lr = 8{,}192$ as for Qwen3-8B, whose RoPE it shares, and Gemma-2-9B at 8k with $\Lr = 1{,}536$ as for Llama-3-8B, i.e., again at their full windows; Jet-4B's linear-attention and sliding-window layers (window 2k) and Gemma-2-9B's sliding-window layers (window 4k, with the soft cap of the attention scores) run as the model computes them.
The two more recent hybrids of Table~\ref{tab:scramblerecent}, Qwen3.5-9B \citep{qwen35} (the released post-trained model, window 262k) and Gemma-4-12B \citep{gemma4} (the base model, since its instruction-tuned version is not a language model of plain text, window 256k), run at 128k with $\Lr = 8{,}192$.
We chose $\Lr$ and $\js$ of the two dense models before any other experiment, among the values that keep $\Lr$ below the half period of band $\js$; they differ from the values that the validation search of Section~\ref{sec:tuning} later selects for the benchmarks.
High-frequency bands have a period below 256 tokens and mid-frequency bands lie between them and the low-frequency bands.
In the hybrids, only the full-attention or global layers change, while their linear-attention and sliding-window layers run as released; their low-frequency bands start at the first band whose half period exceeds $\Lr$, and the dimensions without rotation (192 of 256 in Qwen3.5-9B, 384 of 512 in Gemma-4-12B, which rotates 64 bands with periods of at most 188 tokens and therefore has no mid-frequency bands) join the low-frequency group.
The first 128 tokens are the sinks and keep their true scores in every condition.

\begin{table}[h]
\caption{Random phase (Table~\ref{tab:step2}) on two more recent hybrids at 128k, within their windows. Perplexity, NIAH (passkey) accuracy in parentheses where below 100; Gemma-4-12B has no mid-frequency bands. $^\ast$Far high- and mid-frequency bands removed, far low-frequency bands replaced by their position-only attention.}
\label{tab:scramblerecent}
\centering
\small
\resizebox{0.75\columnwidth}{!}{\input{tables/scramble_win_recent}}
\end{table}

\paragraph{Interventions.}
Let $\mathcal{G}$ be the bands of one group, and $t_j(m, n) = \Real\big[\mathbf{q} _{m}^{j}\, \overline{\mathbf{k} _{n}^{j}}\, e^{i (m - n)\theta_j}\big]$ the term of band $j$ in Equation~\ref{eq:rope}.
For every key $n$ of the chosen field, the score becomes $\sum_{j \notin \mathcal{G}} t_j(m, n) + \sum_{j \in \mathcal{G}} \tilde{t}_j(m, n)$, where
\begin{equation}
\tilde{t}_j(m, n) =
\begin{cases}
0 & \text{(removal)}, \\
\Real\big[\mathbf{q} _{m}^{j}\, \overline{\mathbf{k} _{n}^{j}}\, e^{i (m\theta_j - \phi_{n, j})}\big] & \text{(random phase)}, \\
\Real\big[\bar{\mathbf{q} }^{j}\, \overline{\bar{\mathbf{k} }^{j}}\, e^{i (m - n)\theta_j}\big] & \text{(position-only attention)}.
\end{cases}
\label{eq:interventions}
\end{equation}
The random phase $\phi_{n, j}$ is drawn uniformly from $[0, 2\pi)$, independently for each key and band, and is the same in every layer; the queries keep their true phases, and position-free dimensions are rotated in pairs.
Position-only attention uses the means $\bar{\mathbf{q} }^{j}$ and $\bar{\mathbf{k} }^{j}$ of the query and the key before the rotation, so that it is a function of the distance $m - n$ alone.
The means are computed once per model from eight PG-19 texts of the length of the run that share no book with the evaluation, at every position from 128 onward, for each layer and head (the key per key-value head, after the QK norm of Qwen3); they remain fixed for every prompt.
The streaming and retrieval heads of Table~\ref{tab:static} are the tenth of all query heads with the lowest and the highest DuoAttention gates (102 on Llama-3-8B and 115 on Qwen3-8B), distributed over the layers in proportion to the layer-balanced sets described below (mean gates 0.001 and 0.995 on Llama-3-8B, 0.18 and 0.999 on Qwen3-8B); where only some heads of a key-value group change, every query head receives its own keys.
We verified the implementation of position-only attention against a reference that computes every score from the closed form in float32: on all four models, the perplexities of all conditions agree to within 1\%.

\paragraph{Measures.}
Perplexity is measured over the last quarter of 16 held-out PG-19 windows of the length of the run, and NIAH (passkey) \citep{passkey} over 30 prompts of the same length with five keys at each of six depths; the nearest needle ends 1{,}024 tokens before the question and thus lies in the near field, so an accuracy of 17\% means that only this needle is found.

\paragraph{All interventions.}
Table~\ref{tab:ladderfull} lists the three interventions for every group of each field on the four models of Section~\ref{sec:analysis}; position-only attention on the far high- and mid-frequency bands is not run, since their removal does not change the scores.
Table~\ref{tab:staticall} gives the removal and position-only attention in the near field on the two more recent hybrids next to the dense models.
As in Table~\ref{tab:step2}, position-only attention on the high- and mid-frequency bands recovers most of what their removal costs (e.g., 10.0 instead of 12.5 for the high-frequency bands of Qwen3.5-9B, unmodified 9.8), whereas that of the low-frequency bands does not; in the far row, the far high- and mid-frequency bands are removed and the far low-frequency bands replaced by their position-only attention, with which the models find only the needle of the near field.

\begin{table}[h]
\caption{All three interventions on each group of each field, in all heads; as in Tables~\ref{tab:remove} and~\ref{tab:step2}; --: not run.}
\label{tab:ladderfull}
\centering
\small
\resizebox{\columnwidth}{!}{\input{tables/ladder_full}}
\end{table}

\begin{table*}[h]
\caption{Position-only attention and removal in all heads, as in Table~\ref{tab:remove}; far row: far high- and mid-frequency bands removed.}
\label{tab:staticall}
\centering
\small
\input{tables/static_all}
\end{table*}

\paragraph{Heads and bands.}
We train the gates of DuoAttention \citep{duoattention} with our reimplementation of its procedure (2{,}000 steps on passkeys hidden in a long document, where a gated head attends only to the first 128 and the most recent 256 tokens), using one gate per query head instead of one per key-value head.
The contexts span 1{,}000 to 32{,}000 tokens for the two Qwen3 models and 1{,}000 to 7{,}500 for Llama-3-8B, whose window is 8k.
The half of the heads with the larger gates are the retrieval heads, the other half the streaming heads.
However, streaming heads occur mostly in the early layers (e.g., 82\% of the heads of Qwen3-8B whose gate reaches zero lie in the first twelve layers), so a direct comparison would confound head type with depth.
We therefore compare, within every layer, the $k$ heads with the lowest gates against the $k$ heads with the highest, where $k$ is the smaller of the layer's two counts (344 heads of each kind on Llama-3-8B, 298 on Qwen3-8B and 268 on Qwen3-4B).
Table~\ref{tab:headbandsfull} scrambles one group of bands of every key in such sets only, on 16 held-out PG-19 windows of 8{,}192 tokens with perplexity from position 1{,}024 onward.
With the high-frequency bands scrambled, the streaming side is worse than the retrieval side on all 16 windows of each model; for the low-frequency bands, the order depends on the model.
Table~\ref{tab:staticbalanced} repeats position-only attention on the layer-balanced sets: the pattern of Table~\ref{tab:static} is the same but weaker, since these sets also contain heads with intermediate gates.

\begin{table}[h]
\caption{Perplexity within the training window with one group of bands scrambled in some heads only; the last two sets have the same number of heads in every layer.}
\label{tab:headbandsfull}
\centering
\small
\resizebox{\columnwidth}{!}{\input{tables/headbands_full}}
\end{table}

\begin{table}[h]
\caption{Position-only attention in the layer-balanced streaming or retrieval heads (344 and 298 of each kind), as in Table~\ref{tab:static}.}
\label{tab:staticbalanced}
\centering
\small
\resizebox{\columnwidth}{!}{\input{tables/static_balanced}}
\end{table}

Table~\ref{tab:staticheadsfar} adds the low-frequency bands of both fields to Table~\ref{tab:static}, in the same tenth of the heads.
In the near field, their position-only attention keeps passkey accuracy at 100\% on Llama-3-8B and at 87\% or more on Qwen3-8B, although removing them in the retrieval heads of Llama-3-8B lowers it to 0\%; unlike in all heads (Table~\ref{tab:step2}), the unchanged heads then supply the content.
In the far field, the low-frequency bands of the far keys alone are replaced by their position-only attention or removed.
In either type of head, position-only attention keeps passkey accuracy at 100\% on both models, whereas removing the bands lowers it on Llama-3-8B, in both types of heads, but not on Qwen3-8B.
With a tenth of the heads changed, the other heads thus suffice to find a single far needle, so this experiment cannot attribute the content of the far low-frequency bands to one type of head; the all-heads position-only attention of Table~\ref{tab:step2} shows that the content is needed.

\begin{table}[h]
\caption{Table~\ref{tab:static} with the near low-frequency bands and a far row (far low-frequency bands only), in a tenth of the heads.}
\label{tab:staticheadsfar}
\centering
\small
\resizebox{\columnwidth}{!}{\input{tables/static_heads_far}}
\end{table}

Table~\ref{tab:lagprofile} examines the scores a query assigns to its 256 nearest keys.
Their mean at each distance is the component that position alone determines; we report the share of the variance of these scores that it explains, and the share of its variation over the distance that each group of bands contributes.
Its closed form is $r(\Delta) = \Real \sum_j \bar{\mathbf{q} }^{j}\, \overline{\bar{\mathbf{k} }^{j}}\, e^{i \Delta \theta_j} / \sqrt{d}$; the last column is its correlation with the measured profile.
The profile of the strongest streaming heads stems from the high- and mid-frequency bands, whereas the low-frequency bands contribute about half of that of the strongest retrieval heads.
However, position explains more than half of the nearby scores for only 19\% to 44\% of the strongest streaming heads; thus, streaming heads read the high-frequency bands, but most of them are not purely positional.

\begin{table}[h]
\caption{Scores of the 256 nearest keys by DuoAttention gate: variance explained by the distance alone (median, and heads above 50\%), share of the distance profile per group of bands (medians), and correlation of the closed form with the measured profile.}
\label{tab:lagprofile}
\centering
\small
\resizebox{\columnwidth}{!}{\input{tables/lagprofile}}
\end{table}

\paragraph{Beyond the training window.}
Table~\ref{tab:bands128} repeats the scrambling at 128k, i.e., 16 and 4 times the windows of Llama-3-8B and Qwen3-8B; to keep every band within its trained range at this length, the low-frequency bands of all far keys are held at the distance $\Lr$, while all other phases follow the true distance.
The pattern is the same as within the window.
In the near field, scrambling the high-frequency bands raises perplexity from 11.5 to 716 on Llama-3-8B and from 11.9 to 1{,}264 on Qwen3-8B, the mid-frequency bands to 91.1 and 562, and the low-frequency bands above 6{,}000; in every case, NIAH (passkey) accuracy drops from 100\% to 0\%.
In the far field, however, removing the high-frequency bands lowers perplexity from 11.5 to 11.1 and from 11.9 to 11.8.
The gain grows with the length and also appears on a benchmark: dropping the far high- and mid-frequency bands reduces the perplexity between 512k and 1M tokens from 84.8 to 37.6 on Llama-3-8B and from 11.5 to 10.3 on Qwen3-8B, and raises RULER at 128k from 47.7 to 55.8 and from 68.2 to 70.9.
A single random phase shared by all far keys raises perplexity to 12{,}800 on Llama-3-8B and to 125 on Qwen3-8B, where NIAH (passkey) falls to 17\%; hence, the damage does not stem from confusing the order of the far keys.

\begin{table}[h]
\caption{Random phase and removal at 128k, beyond the training windows, with the far low-frequency bands held at distance $\Lr$: perplexity (PPL) and NIAH (passkey) accuracy in percent.}
\label{tab:bands128}
\centering
\small
\resizebox{\columnwidth}{!}{\input{tables/bands}}
\end{table}

\paragraph{Far bands on long-context tasks (Section~\ref{sec:remove}).}
To test the far field on long-context tasks rather than on perplexity and passkeys, we use Qwen3-4B-Instruct-2507 \citep{qwen3}, which uses QK-norm and was trained on a window of 262{,}144 tokens, at 128k, i.e., within its window.
The near field ($\Lr = 4{,}096$) and the first 128 tokens keep every band at the true distance; the other keys keep their low-frequency bands at the true distance, so nothing is pinned, and there is no calibration.
We remove either the high-frequency bands (bands 0 to 15, period below 256 tokens) or the first half of the bands (0 to 31), which contains all high- and mid-frequency bands at this $\Lr$ ($\js = 30$).
Benchmarks, test sets and protocols are those of Section~\ref{sec:experiments}.
Removing the high-frequency bands changes the scores by at most 2.4 points (LME) and removing both groups by at most 1.4 points, with two of the five scores rising (Table~\ref{tab:farnative}); the multi-key needles of levels 2 and 3, which require telling near-identical keys apart, lose two and one of their 50 items.
The model scores 0 on key-value retrieval of InfiniteBench in all three conditions because it repeats the key before the value and reaches the answer limit of 50 tokens; the first characters of its value match the gold value in 87, 85 and 83 of the 100 prompts.

\begin{table}[h]
\caption{Far bands removed from Qwen3-4B-Instruct-2507 at 128k, within its 256k window (near field of 4,096 tokens and first 128 tokens unchanged, no calibration); test sets, LME with the official judge prompts. Right: RULER tasks.}
\label{tab:farnative}
\centering
\small
\resizebox{\columnwidth}{!}{\input{tables/farnative}}
\end{table}

\paragraph{Sink experiment.}
The prompt is the passkey prompt: an instruction, a repeated filler sentence, the needle sentence and the question, 32{,}768 tokens in total.
The needle ends 8k, 16k, 24k or 28k tokens before the end, with ten keys per depth; in the control, its 25 tokens are replaced by filler, so that every other token keeps its position.
We read the attention of a single query, the position that predicts the first digit of the key, and split it into the first token, the other keys among the first 128 tokens, the needle, the question and the remaining filler.
The retrieval heads, defined as above, account for 82\% of all attention on the needle on Qwen3-8B and 77\% on Qwen3-4B, and they include 57 of the 61 and 55 of the 60 heads that place more than half of their attention on it; on average, a streaming head places 3\% of its attention on the needle and a retrieval head 16\% (Qwen3-8B).

Table~\ref{tab:sinkshift} shows where this attention goes once the needle is removed.
Across all retrieval heads, 43\% of it moves to the first 128 tokens on Qwen3-8B and 38\% on Qwen3-4B.
In layers 7 to 18, the share is 77\% and 70\%, of which 66 and 56 points go to the first token alone, and the strongest heads switch almost entirely: one head in layer 9 of Qwen3-8B shifts from 99\% of its attention on the needle to 97\% on the sinks.
This result does not depend on how strictly the retrieval heads are selected: for the heads whose gate stays at one (277 and 238 heads), the share of the first 128 tokens is 53\% and 45\%, and for the twelve heads with the most attention on the needle, 57\% and 51\%.
Conversely, of the 122 heads of Qwen3-8B that place more than half of their attention on the sinks in ordinary text, 35 are retrieval heads.

\begin{table*}[h]
\caption{\textbf{Without a needle, retrieval heads of the lower-middle layers fall back on the sinks.} Share (percent) of the attention previously on the needle that moves to the first token, the other first 128 tokens (Sinks), the question and the filler; negative: the region also loses attention.}
\label{tab:sinkshift}
\centering
\small
\input{tables/sinkshift}
\end{table*}

\paragraph{Sink level (Section~\ref{sec:calibration}).}
Table~\ref{tab:sinklevel} compares the score of the sink with the best far key for the last query of a 128k prompt from PG-19, under the position scheme without calibration.
The order of the three models is the order of the offsets $\delta$ that the validation search finds for them ($+2$, $0$ and $-2$), so the statistic indicates the direction of the offset before any task is run. Its magnitude, however, does not translate into $\delta$ directly: the median gap on Llama-3-8B is $6.2$ nats and the offset the search returns is $2$, which is why we keep the search.

\begin{table}[h]
\caption{Score of the sink minus the largest low-frequency score of a far key, over the (layer, head) pairs of each model.}
\label{tab:sinklevel}
\centering
\small
\resizebox{\columnwidth}{!}{\input{tables/sinklevel}}
\end{table}

\section{Experimental Details and Results}\label{app:details}

\paragraph{Models.}
OLMo-2-7B denotes OLMo-2-1124-7B-Instruct \citep{olmo2}, trained on a 4k window; Llama-3-8B denotes Meta-Llama-3-8B-Instruct \citep{llama3}, trained on an 8k window; Qwen3-8B and the mixture-of-experts model Qwen3-235B-A22B \citep{qwen3} were trained on a 32k window; the reference model is Llama-3.1-8B-Instruct \citep{llama31}, trained on a 128k window.

\paragraph{Benchmarks.}
The short tasks are MMLU \citep{mmlu}, MMLU-Pro \citep{mmlupro}, GSM8K \citep{gsm8k}, MATH-500 \citep{mathbench} and HumanEval \citep{humaneval}.
At 128k, we use LongMemEval-S \citep{lme} with its 500 questions of about 105k tokens, judged by GPT-4o with the official prompts of the benchmark (one per question type, and one for the 30 abstention questions, on which a model is correct when it states that the question cannot be answered).
We further use RULER \citep{ruler} at 128k with 13 tasks of 50 items each, the 16 English tasks of LongBench v1 \citep{longbench}, the 503 items of LongBench v2 \citep{longbench2} truncated in the middle to 120k, and the 7 English tasks of InfiniteBench \citep{infinitebench} with 100 items each, truncated in the middle to 127k.

HELMET \citep{helmet} runs with its official code, test sets, prompts and metrics at an input length of 131,072 tokens; its average is the mean of its seven categories (Recall, RAG, ICL, Cite, Re-rank, LongQA and Summ), and LongQA and Summ are judged by GPT-4o with the official prompts.
Jet-4B, a base model, follows the HELMET protocol for base models, without a chat template.
The NLU dataset of the ICL category is no longer on the Hugging Face Hub; we rebuild it from its original CSV file with the logic of the official loading script.
On Qwen3-235B-A22B, we run the first 40 test items of each dataset, a prefix of the full test set, in which a question counts as one item together with all its depths.

For PG-19, no single book reaches 1M tokens, so we concatenate the first books of PG-19 with at least 1.1M characters, taken from its test, validation and training splits, without their Project Gutenberg headers, into one stream and report the perplexity over positions 512k to 1M; the streams of 2M and 4M tokens continue with further books.
This tests whether language modeling stays stable when the context holds a very large number of tokens.
NIAH (passkey) hides one key in repeated filler at three depths, with 3 samples per depth at every length (two of the depths coincide at 8k).
In NIAH (4 needles), an item passes if at least two of the four numbers are returned, with 20 items per length, except 10 for Qwen3-235B-A22B beyond 256k and for \ours{} on OLMo-2-7B at 1M.
We say that a method \emph{works} at a length if it answers at least 85\% of the NIAH (passkey) samples or passes at least 50\% of the NIAH (4 needles) items.
Decoding is greedy.

\paragraph{NIAH (passkey).}
On Llama-3-8B, \ours{} answers every sample up to 4M tokens, $512\times$ the training window, whereas DCA and ReRoPE fall below 85\% from 512k onward and no other baseline works beyond 128k (Table~\ref{tab:passkey}).
On the two Qwen3 models, ReRoPE matches \ours{} up to 4M ($128\times$), and DCA up to 2M.
On OLMo-2-7B, \ours{} answers every sample up to 4M, i.e., at $1024\times$ the training window; ReRoPE, once tuned on the validation set, achieves the same, while the other baselines stop working by 256k.
On Gemma-2-9B and Jet-4B, ReRoPE also reaches 4M, followed by Jet-Long (256k and 1M) and, on Jet-4B, DCA (1M).

\paragraph{NIAH (4 needles).}
On Llama-3-8B, \ours{} passes 90\% of the items at 256k and 85\% at 512k, whereas every baseline scores 0\% from 256k onward.
On Qwen3-8B, it passes 80\%, 45\% and 25\% at 256k, 512k and 1M, against 45\%, 15\% and 5\% for ReRoPE, the best baseline; DPE also reaches 45\% at 256k but passes no item at 512k, and the others stay at or below 35\% at 256k.
On Qwen3-235B-A22B, \ours{} passes 95\%, 90\% and 50\% at 256k, 512k and 1M; the tuned ReRoPE keeps pace with it up to 512k (95\% and 100\%), while no other baseline passes more than 20\% at 512k.
At 1M, the baselines were not run on this model, because their cache no longer fits on the four GPUs that suffice for \ours{} (Section~\ref{sec:cost}).
On OLMo-2-7B, ReRoPE leads up to 32k (80\% against 65\%) but drops to 15\% at 64k and to 0\% at 256k, whereas \ours{} still passes 45\% at 64k, 35\% at 128k and 20\% at 256k.
With the hint, \ours{} reaches 80\% at 1M on Qwen3-8B and 100\% on Qwen3-235B-A22B (from 25\% and 50\%), and 100\% at 256k and 90\% at 512k on Llama-3-8B, while ReRoPE reaches 75\% at 512k on Qwen3-8B (Table~\ref{tab:niah4}).

\paragraph{Perplexity.}
Between 512k and 1M, \ours{} has a perplexity of 16.0 on Llama-3-8B, 10.9 on Qwen3-8B, 7.8 on Qwen3-235B-A22B and 32.1 on OLMo-2-7B, against 12.3, 12.8, 8.8 and 16.7 between 64k and 128k.
It is the lowest of all methods on Llama-3-8B and OLMo-2-7B.
On Qwen3-8B, three methods lie within 0.3 of each other: the tuned ReRoPE (10.7), \ours{} (10.9) and DCA (11.0); on Qwen3-235B-A22B, the tuned ReRoPE is 0.1 lower than \ours{} (7.7 against 7.8).
Several other methods calibrated for 128k reach values from the hundreds to the tens of thousands at these lengths; this includes DPE on Qwen3-8B (1063.0), whose setting was found on the validation set at 128k, whereas Self-Extend degrades less on the two Qwen3 models (42.9 and 23.1).
Up to 4M, the perplexity of \ours{} rises slowly, to 37.2 on Llama-3-8B, 20.5 on Qwen3-8B, 11.8 on Qwen3-235B-A22B and 62.6 on OLMo-2-7B between 2M and 4M; the tuned ReRoPE remains slightly lower on the two Qwen3 models (18.0 and 11.5) and higher on OLMo-2-7B (85.7).

\paragraph{Benchmarks at 128k.}
In Table~\ref{tab:long}, numbers equal at the displayed precision share the best of their ranks, and the next number takes the rank after them (1, 1, 3).
The average ranks of \ours{} are 1.14 on OLMo-2-7B, 1.71 on Llama-3-8B and 2.43 on Qwen3-8B, ahead of ReRoPE (1.86), DPE and DCA (3.57), and Jet-Long and ReRoPE (3.57), respectively; on Qwen3-235B-A22B, it shares the first place with Self-Extend (3.14).
On OLMo-2-7B, \ours{} reaches 35.0 on LME and 52.5 on RULER; the tuned ReRoPE is slightly ahead on LME (35.6) and second in every other column (47.3 on RULER), while no other baseline exceeds 12.4 on RULER or 6.0 on LME.
On Llama-3-8B, \ours{} reaches 37.6 on LME, whereas the best baseline scores 14.4: between 71\% and 89\% of the answers of Self-Extend, DPE, Jet-Long and ReRoPE to the answerable questions state that the conversation does not contain the information (identified by their opening phrases), against 20\% for \ours{}, 24\% for NTK-Dynamic and 35\% for YaRN.
On this model, \ours{} also leads InfiniteBench (27.3 versus 25.9 for DCA), whereas DPE and Self-Extend lead RULER (60.3 and 58.1 versus 55.9); LongBench v1 barely separates the methods (44.7 to 46.8, except YaRN).
On Qwen3-8B, \ours{} leads LME (47.4 against 47.2 for YaRN) and shares the lead on RULER with Jet-Long (79.9); however, it is last on LongBench v2 (29.8 versus 35.2 for YaRN).
On Qwen3-235B-A22B, \ours{} leads InfiniteBench (37.4), is 0.2 points behind Self-Extend and DPE on LME (59.8 versus 60.0) and second on PG-19, but it is fourth on RULER, 4.4 points behind Jet-Long, which also leads both versions of LongBench (44.1 versus 41.7 on LongBench v2).
Tables~\ref{tab:ruler}, \ref{tab:lme}, \ref{tab:ib} and~\ref{tab:helmet} report the results per task or category.

\paragraph{Short tasks.}
Table~\ref{tab:short} reports the mean accuracy over the five short tasks, and Table~\ref{tab:shortdetail} every task.
All methods except YaRN remain within 0.4 points of the unmodified model, whereas YaRN loses up to 20.7 points.

\begin{table}[h]
\caption{\textbf{Except YaRN, no method changes the short tasks by more than 0.4 points.} Mean accuracy over the five tasks for the unmodified model and each method's difference in points; $=$: prompts unchanged at this length, not run.}
\label{tab:short}
\centering
\small
\setlength{\tabcolsep}{4.5pt}
\resizebox{\columnwidth}{!}{\input{tables/short}}
\end{table}

\begin{table*}[h]
\caption{Accuracy in percent on the five short tasks; $=$: prompts unchanged at this length, not run.}
\label{tab:shortdetail}
\centering
\small
\input{tables/short_detail}
\end{table*}

\paragraph{Comparison with Llama-3.1-8B.}
With \ours{}, Llama-3-8B scores 28.4 on LongBench v2 against 28.0 for Llama-3.1-8B and 46.2 against 49.5 on LongBench v1.
However, LME shows a gap of 11 points (37.6 versus 48.6), InfiniteBench a similar gap (27.3 versus 38.1) and RULER a larger one (55.9 versus 77.0).
These gaps lie mainly in multi-key needles, variable tracking and key-value retrieval (Tables~\ref{tab:ruler} and~\ref{tab:ib}).
On Llama-3-8B at the band-intervention setting, dropping the far high- and mid-frequency bands leaves variable tracking unchanged (35.6 against 34.0 with the bands kept), whereas the sink pivot lowers it as $c$ grows (22.4 at $c = 0.5$ and 0.4 at $c = 2$; \ours{} at its own setting with $c = 1$: 11.6).
The gap on variable tracking thus comes mainly from the calibration, whose $c$ is chosen for the mean of RULER and LME, rather than from the dropped bands.

\begin{figure*}[h]
\centering
\includegraphics[width=0.94\textwidth]{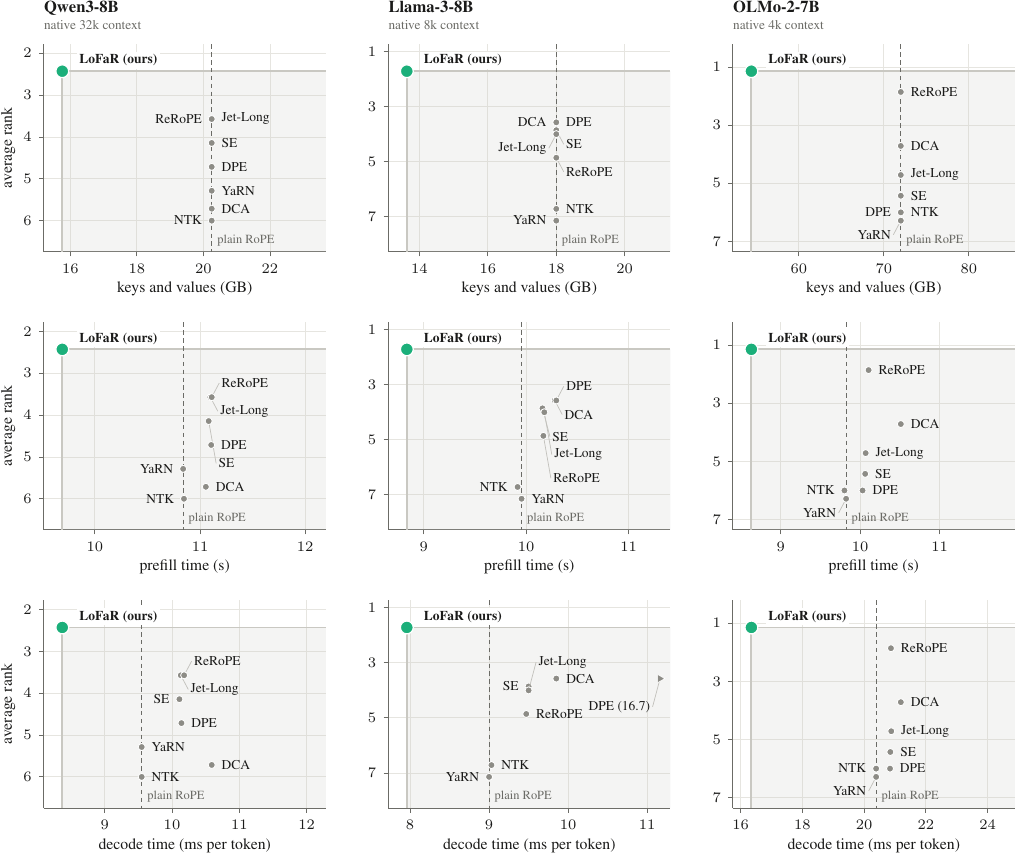}
\caption{\textbf{Among the compared methods, only \ours{} needs less memory, prefill time and decode time than the unmodified model (dashed lines).} Average rank of Table~\ref{tab:long} against cost for one 128k prompt at batch size 1; solid line: Pareto front; triangles: methods off the axis, with their value.}
\label{fig:pareto}
\end{figure*}

\paragraph{Efficiency.}
Figure~\ref{fig:pareto} plots the average rank of Table~\ref{tab:long} against three costs, measured with the same engine for all methods in a single session; \ours{} alone forms the Pareto front on every model and for every cost.
For one prompt of 128k tokens on one GPU, \ours{} stores 13.6 GB of keys and values against 18.0 GB for plain attention on Llama-3-8B, 15.8 against 20.3 GB on Qwen3-8B and 54.4 against 72.0 GB on OLMo-2-7B.
Its prefill takes 8.8 against 10.0 seconds on Llama-3-8B, 9.7 against 10.8 on Qwen3-8B and 8.6 against 9.8 on OLMo-2-7B.
At batch size 1, it decodes a token in 8.0 against 9.0 milliseconds on Llama-3-8B, 8.4 against 9.6 on Qwen3-8B and 16.4 against 20.4 on OLMo-2-7B, whereas every baseline is as slow as plain attention or slower in both phases.

\paragraph{Dropping the far high-frequency bands.}
The second row of Table~\ref{tab:ablation} is a variant of \ours{} whose far keys keep every band, as the sink keys do: their high- and mid-frequency bands at the true distance and their low-frequency bands at the distance $\Lr$; the near field, the sinks and the calibration ($c$, $\delta$) are those of \ours{}.
On the validation subset of 270 prompts, keeping these bands costs 4.7 points on Qwen3-8B and 11.3 on Llama-3-8B, and both RULER and LME decrease.
The third row instead holds every band of the far keys at the distance $\Lr$, the far field of ReRoPE, with the sinks and the calibration of \ours{} ($c$ and $\delta$ not searched again); it costs 7.4 points on Qwen3-8B and 4.9 on Llama-3-8B.
The last row is the tuned ReRoPE of Table~\ref{tab:long} with the same high- and mid-frequency bands of its far keys removed (its window not searched again): on Qwen3-8B it scores 56.6, as ReRoPE does, although 99 of the 195 RULER answers and 47 of the 75 LME answers differ; on Llama-3-8B it scores 34.8 against 30.3, mostly from RULER (61.5 against 55.2).
Without calibration and at the band-intervention setting of Appendix~\ref{app:analysis}, the order is the same on the test benchmarks (RULER 68.2 against 70.9 on Qwen3-8B and 47.7 against 55.8 on Llama-3-8B, as reported there).

\paragraph{Pivoting at the sink.}
Table~\ref{tab:calib} uses the validation subset of 270 prompts with $\delta = 0$ and both models at their $\Lr$ and $\js$; the score is the mean of RULER and LME.
On Qwen3-8B, scaling the whole row around zero raises LME from 34.7 to 37.3 between $c = 2$ and $c = 3$, but RULER falls from 78.8 to 73.5, and scaling only the far field around zero lowers LME to 0.0 at $c = 3$.
In contrast, pivoting at the sink raises LME from 25.3 to 42.7 and RULER from 73.9 to 80.1 at $c = 2$.
On Llama-3-8B, where calibration matters most (LME 4.0 without it), the sink pivot scores 47.1 at $c = 1$, against 44.9 for the far field around zero and 43.7 for the whole row, and it attains the highest LME (37.3 against 30.7 for both).
Scaling the far field around zero does not fail on this model, but it remains 2 to 4 points below the sink pivot.
The first row of Table~\ref{tab:ablation} is \ours{} at its reported setting, which uses $\delta = 2$ on Llama-3-8B (47.2, against 47.1 at $\delta = 0$), and the alternatives there are the best cells of Table~\ref{tab:calib}.

\begin{table}[h]
\caption{\textbf{The sink pivot scores best on both models at every $c$.} Validation scores with $\delta = 0$ (Score: mean of RULER and LME).}
\label{tab:calib}
\centering
\small
\resizebox{\columnwidth}{!}{\input{tables/calib}}
\end{table}

\paragraph{Position of the far keys.}
In Table~\ref{tab:slowpos}, the low-frequency bands of all far keys of \ours{} are moved to another distance, with everything else unchanged: Qwen3-8B at $\Lr = 8{,}192$, $\js = 38$ and $c = 3$, and Llama-3-8B at $\Lr = 1{,}024$, $\js = 32$, $c = 1$ and $\delta = 2$; the sinks remain at the distance $\Lr$.
The random distance is drawn for every far key between $\Lr$ and the half period of band $\js$.
PPL is the perplexity over 16 whole windows of 128k tokens from PG-19, and NIAH (passkey) uses 9 prompts at each length.
A random distance beyond $\Lr$ for every far key has almost no effect (11.78 versus 11.80 and 13.06 versus 13.08).
At the position of the query, in contrast, perplexity rises by 21\% on Qwen3-8B (15.89) and almost fourfold on Llama-3-8B (43.54), although passkey accuracy stays at 100\%: the far text then reads as near text and competes with the true near field.
A distance ahead of the query, a phase outside the trained range, severely degrades both models.

\begin{table}[h]
\caption{\textbf{The edge of the near field is as good as random distances beyond it; inside the near field or ahead of the query hurts.} The far low-frequency bands moved to another distance; PPL over 16 PG-19 windows of 128k; NIAH (passkey) accuracy at 128k and 256k (9 prompts).}
\label{tab:slowpos}
\centering
\small
\resizebox{\columnwidth}{!}{\input{tables/slowpos}}
\end{table}
\begin{figure*}[h]
\centering
\includegraphics[width=\textwidth]{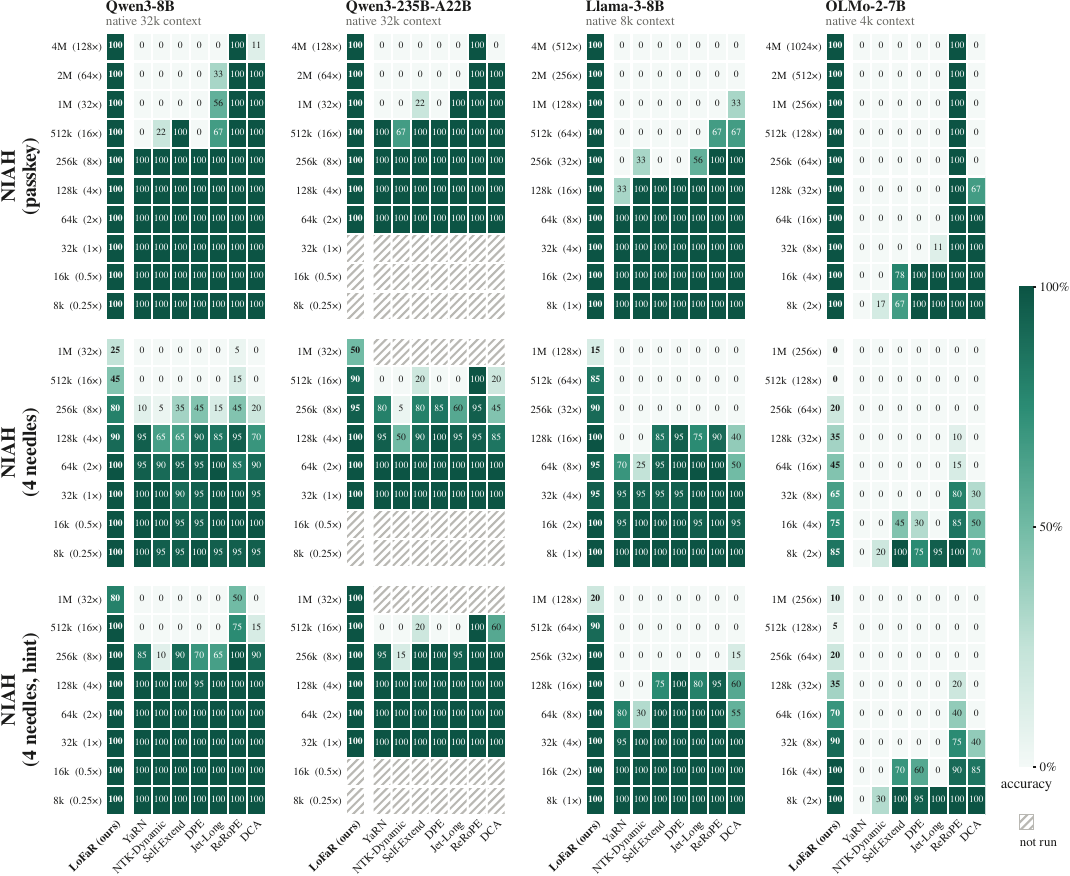}
\caption{Accuracy of the three NIAH tests by length (in parentheses: multiple of the training window). Hatched: not run; on Qwen3-235B-A22B, NIAH (passkey) starts at twice the window and the baselines were not run at 1M.}
\label{fig:retrieval_full}
\end{figure*}

\begin{table*}[h]
\caption{NIAH (4 needles) pass rate in percent; with two numbers: without and with the hint; --: not run, as the cache does not fit on our GPUs.}
\label{tab:niah4}
\centering
\small
\input{tables/niah4}
\end{table*}

\begin{table*}[h]
\caption{NIAH (passkey): correct out of 9 samples per length (3 per depth; 6 and 3 for Qwen3-235B-A22B at 2M and 4M); --: not evaluated, at or below the 32k training length of Jet-Nemotron-4B and Qwen3-235B-A22B, or after a length with fewer than half correct (for YaRN and NTK-Dynamic on OLMo-2-7B, already at 8k: 0/6 and 1/6).}\label{tab:passkey}
\centering
\small
\input{tables/passkey}
\end{table*}

\begin{table*}[h]
\caption{RULER at 128k: 13 tasks with 50 items each, grouped as in the DPE paper.}
\label{tab:ruler}
\centering
\small
\input{tables/ruler}
\end{table*}

\begin{table*}[h]
\caption{LME accuracy in percent by question type (official judge prompts). SS: single session; Abst.: the 30 abstention questions.}
\label{tab:lme}
\centering
\small
\input{tables/lme}
\end{table*}

\begin{table*}[h]
\caption{InfiniteBench truncated in the middle to 127k, official prompts and scorers, 100 items per task.}
\label{tab:ib}
\centering
\small
\input{tables/ib}
\end{table*}

\begin{table*}[h]
\caption{HELMET at 128k by category (official code, test sets and metrics; LongQA and Summ judged by GPT-4o). Avg.: mean of the seven categories, the HELMET column of Table~\ref{tab:long}. $^*$: first 40 test items of each dataset.}
\label{tab:helmet}
\centering
\small
\input{tables/helmet}
\end{table*}

\section{Engineering Implementation}\label{app:engine}

All methods, i.e., \ours{}, the seven baselines and the unmodified models, run in one inference engine that we wrote for this work and release as open source.
Each method is expressed as rotary tables and attention passes over a shared store of keys and values, so that every method runs on the same kernels and receives the same optimizations; we spent the same effort on the baselines as on \ours{}, so that Section~\ref{sec:efficiency} compares methods rather than implementations.

\paragraph{Shared by all methods.}
Attention is exact and runs on FlashAttention-3 \citep{fa3} on Hopper GPUs and FlashAttention-4 \citep{fa4} on Blackwell GPUs; the position schemes of the baselines (e.g., the grouped positions of Self-Extend and Jet-Long, the chunks of DCA, the per-head planes of DPE and the two passes of ReRoPE) become tables and passes for these kernels rather than slower custom attention.
The store of keys and values is allocated once, before the prefill, in a fixed memory arena, so that no allocation happens during generation.
The prefill runs in chunks of 32k query rows; a model whose cache does not fit on one GPU is split by layers over several GPUs, and the chunks then flow through the shards as a pipeline.
Every decoding step of every method is captured once as a CUDA graph and replayed, which removes the launch overhead of the many small kernels of a step; the step uses fused kernels for the projections with their normalization and rotation, a matrix--vector kernel for products with a single query row, and attention tiles sized to the query heads of a key head in grouped-query attention.
For every model, we verified the engine against the reference implementation in Hugging Face Transformers by teacher-forced perplexity and greedy decoding.

\paragraph{Specific to \ours{}.}
Far keys are stored with their low-frequency dimensions only, next to values of full width.
In the prefill, a Triton kernel computes the far pass on these narrow keys and wide values.
In decoding, the far pass and the pass over the near tokens and sinks run concurrently as two branches of the captured graph, and one fused kernel merges them and applies the sink reference and the pivot of the calibration (Section~\ref{sec:calibration}).

\paragraph{Measurement.}
The costs of Section~\ref{sec:efficiency} and Figure~\ref{fig:pareto} are measured with this engine on one H200 GPU, for all methods in a single session on an otherwise idle machine: one prompt of 128k tokens from a held-out PG-19 window at batch size 1.
Each method runs once to build its tables and graphs and then repeatedly; we report the medians of the prefill time and of the decoding time per token over 128 generated tokens, and the size of the keys and values that the engine stores.
Decoding at batch size 1 is bound by memory bandwidth: a decoding step of \ours{} reads 0.79 to 0.87 times the bytes of the unmodified model, and it takes 0.80 to 0.89 times as long.

%% file: tables/scramble_win_recent.tex
\begin{tabular}{@{}l rr@{}}
\toprule
Random phase on & Qwen3.5-9B & Gemma-4-12B \\
\midrule
No intervention & 9.8 & 9.0 \\
\midrule
\multicolumn{3}{@{}l}{\emph{Near field}} \\
\quad high-frequency bands & 12.2 & 16.5 \\
\quad mid-frequency bands & 12.2 & -- \\
\quad low-frequency bands & 12.7\pk{83} & 10.3\pk{83} \\
\quad high- and mid-frequency bands & 16.3 & -- \\
\midrule
\multicolumn{3}{@{}l}{\emph{Far field}} \\
\quad high-frequency bands & 9.8 & 9.0 \\
\quad mid-frequency bands & 9.8 & -- \\
\quad low-frequency bands & 13.6\pk{17} & 12.3\pk{0} \\
\quad high- and mid-frequency bands & 9.8 & -- \\
\midrule
\multicolumn{3}{@{}l}{\emph{Far field, position-only attention instead of a random phase}} \\
\quad low-frequency bands$^\ast$ & 10.7\pk{17} & 10.0\pk{17} \\
\bottomrule
\end{tabular}

%% file: tables/ladder_full.tex
\begin{tabular}{@{}l rrrr@{}}
\toprule
 & Llama-3-8B & Qwen3-8B & Jet-Nemotron-4B & Gemma-2-9B \\
\midrule
No intervention & 11.9 & 12.8 & 11.5 & 11.8 \\
\midrule
\multicolumn{5}{@{}l}{\emph{Near field, high-frequency bands}} \\
\quad removed & 754\pk{0} & 1{,}309\pk{0} & 12.8 & 32.3\pk{67} \\
\quad random phase & 586\pk{0} & 889\pk{0} & 12.7 & 28.0\pk{43} \\
\quad position-only attention & 29.6 & 24.1 & 11.6 & 12.9 \\
\midrule
\multicolumn{5}{@{}l}{\emph{Near field, mid-frequency bands}} \\
\quad removed & 43.3 & 122\pk{23} & 12.7 & 12.5 \\
\quad random phase & 63.8 & 302\pk{0} & 12.6 & 12.7 \\
\quad position-only attention & 13.1 & 18.0 & 11.6 & 11.9 \\
\midrule
\multicolumn{5}{@{}l}{\emph{Near field, low-frequency bands}} \\
\quad removed & 7{,}536\pk{0} & 367\pk{0} & 12.8\pk{30} & 18.5\pk{80} \\
\quad random phase & 36{,}398\pk{0} & 3{,}806\pk{0} & 14.6\pk{0} & 130\pk{0} \\
\quad position-only attention & 76.2\pk{0} & 186\pk{0} & 12.5\pk{97} & 16.5\pk{90} \\
\midrule
\multicolumn{5}{@{}l}{\emph{Near field, high- and mid-frequency bands}} \\
\quad removed & 686\pk{0} & 2{,}079\pk{0} & 14.5 & 35.1\pk{70} \\
\quad random phase & 453\pk{0} & 1{,}763\pk{0} & 14.3 & 31.8\pk{67} \\
\quad position-only attention & 65.9\pk{23} & 64.0\pk{87} & 11.8 & 14.0\pk{97} \\
\midrule
\multicolumn{5}{@{}l}{\emph{Far field, high-frequency bands}} \\
\quad removed & 11.9 & 12.8 & 11.5 & 11.8 \\
\quad random phase & 11.9 & 12.8 & 11.5 & 11.8 \\
\quad position-only attention & -- & -- & -- & -- \\
\midrule
\multicolumn{5}{@{}l}{\emph{Far field, mid-frequency bands}} \\
\quad removed & 11.9 & 12.8 & 11.5 & 11.8 \\
\quad random phase & 11.9 & 12.8 & 11.5 & 11.8 \\
\quad position-only attention & -- & -- & -- & -- \\
\midrule
\multicolumn{5}{@{}l}{\emph{Far field, low-frequency bands}} \\
\quad removed & 4{,}412\pk{0} & 71.2\pk{0} & 12.7\pk{17} & 69.4\pk{0} \\
\quad random phase & 20{,}991\pk{0} & 3{,}752\pk{0} & 14.6\pk{0} & 194\pk{0} \\
\quad position-only attention & 12.8\pk{17} & 13.2\pk{17} & 11.6\pk{17} & 12.4\pk{43} \\
\midrule
\multicolumn{5}{@{}l}{\emph{Far field, high- and mid-frequency bands}} \\
\quad removed & 11.9 & 12.8 & 11.5 & 11.8 \\
\quad random phase & 11.9 & 12.8 & 11.5 & 11.8 \\
\quad position-only attention & -- & -- & -- & -- \\
\bottomrule
\end{tabular}

%% file: tables/static_all.tex
\resizebox{\textwidth}{!}{%
\begin{tabular}{@{}l rr rr rr rr@{}}
\toprule
\multicolumn{9}{@{}l}{\textbf{(a) All heads}} \\[2pt]
 & \multicolumn{2}{c}{Llama-3-8B} & \multicolumn{2}{c}{Qwen3-8B} & \multicolumn{2}{c}{Qwen3.5-9B} & \multicolumn{2}{c}{Gemma-4-12B} \\
\cmidrule(lr){2-3} \cmidrule(lr){4-5} \cmidrule(lr){6-7} \cmidrule(l){8-9}
Bands & Pos.-only & Removed & Pos.-only & Removed & Pos.-only & Removed & Pos.-only & Removed \\
\midrule
No intervention & \multicolumn{2}{c}{11.9} & \multicolumn{2}{c}{12.8} & \multicolumn{2}{c}{9.8} & \multicolumn{2}{c}{9.0} \\
\midrule
\multicolumn{9}{@{}l}{\emph{Near field}} \\
\quad high-frequency bands & 29.6 & 754\pk{0} & 24.1 & 1{,}309\pk{0} & 10.0 & 12.5 & 11.3 & 17.1 \\
\quad mid-frequency bands & 13.1 & 43.3 & 18.0 & 122\pk{23} & 10.0 & 12.3 & -- & -- \\
\quad high- and mid-frequency bands & 65.9\pk{23} & 686\pk{0} & 64.0\pk{87} & 2{,}079\pk{0} & 11.0 & 19.2 & -- & -- \\
\quad low-frequency bands & 76.2\pk{0} & 7{,}536\pk{0} & 186\pk{0} & 367\pk{0} & 12.7\pk{83} & 12.8\pk{83} & 10.7\pk{83} & 10.0\pk{83} \\
\quad all bands & 197\pk{0} & 59{,}072\pk{0} & 2{,}482\pk{0} & 1{,}278\pk{0} & 12.8\pk{83} & 13.0\pk{83} & 11.7\pk{83} & 11.7\pk{83} \\
\midrule
\multicolumn{9}{@{}l}{\emph{Far field, high- and mid-frequency bands removed}} \\
\quad low-frequency bands & 12.7\pk{17} & 7{,}138\pk{0} & 13.2\pk{17} & 14.7\pk{17} & 10.7\pk{17} & 11.1\pk{17} & 10.0\pk{17} & 10.4\pk{17} \\
\bottomrule
\end{tabular}
}

%% file: tables/headbands_full.tex
\begin{tabular}{@{}l r rrr@{}}
\toprule
Scrambled in & Heads & High & Mid & Low \\
\midrule
\multicolumn{5}{@{}l}{\emph{Llama-3-8B}, unmodified: 12.3} \\
All heads & 1024 & 576 & 67.1 & 20{,}385 \\
Streaming half & 512 & 380 & 47.4 & 28{,}191 \\
Retrieval half & 512 & 14.4 & 15.5 & 9{,}028 \\
Same number per layer: streaming & 344 & 31.8 & 17.2 & 23{,}728 \\
Same number per layer: retrieval & 344 & 13.3 & 14.2 & 2{,}224 \\
\midrule
\multicolumn{5}{@{}l}{\emph{Qwen3-8B}, unmodified: 13.9} \\
All heads & 1152 & 843 & 243 & 4{,}694 \\
Streaming half & 576 & 350 & 176 & 2{,}232 \\
Retrieval half & 576 & 18.0 & 21.3 & 180 \\
Same number per layer: streaming & 298 & 21.8 & 28.7 & 52.0 \\
Same number per layer: retrieval & 298 & 15.1 & 19.7 & 72.8 \\
\midrule
\multicolumn{5}{@{}l}{\emph{Qwen3-4B}, unmodified: 18.7} \\
All heads & 1152 & 2{,}151 & 635 & 73{,}582 \\
Streaming half & 576 & 662 & 359 & 39{,}518 \\
Retrieval half & 576 & 21.8 & 55.1 & 4{,}551 \\
Same number per layer: streaming & 268 & 35.6 & 31.5 & 93.8 \\
Same number per layer: retrieval & 268 & 18.3 & 35.5 & 149 \\
\bottomrule
\end{tabular}

%% file: tables/static_balanced.tex
\begin{tabular}{@{}l rr rr rr rr@{}}
\toprule
 & \multicolumn{4}{c}{Llama-3-8B} & \multicolumn{4}{c}{Qwen3-8B} \\
\cmidrule(lr){2-5} \cmidrule(l){6-9}
 & \multicolumn{2}{c}{Streaming} & \multicolumn{2}{c}{Retrieval} & \multicolumn{2}{c}{Streaming} & \multicolumn{2}{c}{Retrieval} \\
\cmidrule(lr){2-3} \cmidrule(lr){4-5} \cmidrule(lr){6-7} \cmidrule(l){8-9}
Bands & Pos.-only & Removed & Pos.-only & Removed & Pos.-only & Removed & Pos.-only & Removed \\
\midrule
\multicolumn{9}{@{}l}{\emph{Near field}} \\
\quad high-frequency bands & 13.2 & 37.8 & 12.2 & 13.0 & 13.3 & 20.7 & 13.0 & 14.0 \\
\quad mid-frequency bands & 11.8 & 17.0 & 12.1 & 13.7 & 13.5 & 24.0 & 13.2 & 14.8 \\
\quad high- and mid-frequency bands & 17.3 & 50.6\pk{97} & 12.9 & 20.3 & 16.2 & 39.7\pk{97} & 14.0 & 19.7 \\
\quad low-frequency bands & 17.8 & 2{,}322\pk{0} & 16.6\pk{83} & 2{,}331\pk{0} & 39.7\pk{93} & 47.2\pk{90} & 17.5\pk{23} & 18.8\pk{0} \\
\quad all bands & 45.1 & 8{,}261\pk{0} & 17.8\pk{83} & 2{,}340\pk{0} & 72.2 & 136\pk{17} & 20.1\pk{10} & 20.0\pk{3} \\
\bottomrule
\end{tabular}

%% file: tables/static_heads_far.tex
\begin{tabular}{@{}l rr rr rr rr@{}}
\toprule
 & \multicolumn{4}{c}{Llama-3-8B} & \multicolumn{4}{c}{Qwen3-8B} \\
\cmidrule(lr){2-5} \cmidrule(l){6-9}
 & \multicolumn{2}{c}{Streaming} & \multicolumn{2}{c}{Retrieval} & \multicolumn{2}{c}{Streaming} & \multicolumn{2}{c}{Retrieval} \\
\cmidrule(lr){2-3} \cmidrule(lr){4-5} \cmidrule(lr){6-7} \cmidrule(l){8-9}
Bands & Pos.-only & Removed & Pos.-only & Removed & Pos.-only & Removed & Pos.-only & Removed \\
\midrule
No intervention & \multicolumn{4}{c}{11.9} & \multicolumn{4}{c}{12.8} \\
\midrule
\multicolumn{9}{@{}l}{\emph{Near field}} \\
\quad high-frequency bands & 11.9 & 35.2 & 11.9 & 12.0 & 13.1 & 14.6 & 13.0 & 12.8 \\
\quad mid-frequency bands & 11.9 & 14.2 & 11.9 & 12.1 & 13.1 & 14.3 & 13.0 & 13.1 \\
\quad high- and mid-frequency bands & 12.2 & 37.2 & 12.0 & 13.2 & 13.6 & 16.1 & 13.3 & 13.3 \\
\quad low-frequency bands & 12.2 & 94.5\pk{63} & 12.6 & 95.1\pk{0} & 13.6 & 14.2 & 13.9\pk{87} & 14.2\pk{90} \\
\midrule
\multicolumn{9}{@{}l}{\emph{Far field}} \\
\quad low-frequency bands & 11.9 & 88.4\pk{27} & 12.1 & 55.5\pk{0} & 12.8 & 13.1 & 13.0 & 13.7 \\
\bottomrule
\end{tabular}

%% file: tables/lagprofile.tex
\begin{tabular}{@{}l r rr rrr r@{}}
\toprule
 & & \multicolumn{2}{c}{Explained by distance} & \multicolumn{3}{c}{Share of the profile} & \\ \cmidrule(lr){3-4} \cmidrule(lr){5-7}
Gate & Heads & Median & Above 50\% & High & Mid & Low & Closed form \\
\midrule
\multicolumn{8}{@{}l}{\emph{Llama-3-8B}} \\
0 (streaming) & 394 & 48\% & 44\% & 0.29 & 0.50 & 0.18 & 1.00 \\
below the median & 118 & 31\% & 14\% & 0.14 & 0.53 & 0.28 & 1.00 \\
above the median & 388 & 22\% & 5\% & 0.12 & 0.47 & 0.38 & 0.99 \\
1 (retrieval) & 124 & 14\% & 5\% & 0.10 & 0.36 & 0.51 & 0.96 \\
\midrule
\multicolumn{8}{@{}l}{\emph{Qwen3-8B}} \\
0 (streaming) & 300 & 36\% & 19\% & 0.33 & 0.57 & 0.06 & 1.00 \\
below the median & 273 & 29\% & 10\% & 0.22 & 0.53 & 0.15 & 0.99 \\
above the median & 302 & 16\% & 6\% & 0.09 & 0.37 & 0.46 & 0.98 \\
1 (retrieval) & 277 & 13\% & 5\% & 0.09 & 0.35 & 0.48 & 0.96 \\
\midrule
\multicolumn{8}{@{}l}{\emph{Qwen3-4B}} \\
0 (streaming) & 347 & 35\% & 19\% & 0.30 & 0.57 & 0.08 & 1.00 \\
below the median & 226 & 27\% & 10\% & 0.22 & 0.52 & 0.14 & 0.99 \\
above the median & 341 & 18\% & 6\% & 0.10 & 0.37 & 0.44 & 0.98 \\
1 (retrieval) & 238 & 14\% & 6\% & 0.07 & 0.22 & 0.64 & 0.93 \\
\bottomrule
\end{tabular}

%% file: tables/bands.tex
\begin{tabular}{@{}l rr rr@{}}
\toprule
 & \multicolumn{2}{c}{Llama-3-8B} & \multicolumn{2}{c}{Qwen3-8B} \\ \cmidrule(lr){2-3} \cmidrule(l){4-5}
Intervention & PPL & Passkey & PPL & Passkey \\
\midrule
No intervention & 11.5 & 100 & 11.9 & 100 \\
\midrule
\multicolumn{5}{@{}l}{\emph{Near field, random phase on}} \\
\quad high-frequency bands & 716 & 0 & 1{,}264 & 0 \\
\quad mid-frequency bands & 91.1 & 0 & 562 & 0 \\
\quad low-frequency bands & 10{,}322 & 0 & 6{,}174 & 0 \\
\midrule
\multicolumn{5}{@{}l}{\emph{Far field, random phase on}} \\
\quad high-frequency bands & 11.5 & 100 & 11.9 & 100 \\
\quad mid-frequency bands & 11.5 & 100 & 11.9 & 100 \\
\quad low-frequency, one phase per key & 12{,}724 & 0 & 7{,}889 & 0 \\
\quad low-frequency, one phase for all keys & 12{,}800 & 0 & 125 & 17 \\
\midrule
\multicolumn{5}{@{}l}{\emph{Far field, bands removed}} \\
\quad high-frequency bands & 11.1 & 100 & 11.8 & 100 \\
\bottomrule
\end{tabular}

%% file: tables/farnative.tex
\begin{tabular}{@{}l ccccc cc@{}}
\toprule
 & LME & RULER & LB v1 & LB v2 & IB & VT & Multi-key 1/2/3 \\
\midrule
Unmodified & 43.4 & 84.7 & 47.2 & 34.6 & 31.8 & 93.2 & 100/94/100 \\
Far high removed & 41.0 & 84.7 & 47.0 & 33.8 & 32.4 & 92.4 & 100/94/100 \\
Far high + mid removed & 42.0 & 84.4 & 47.4 & 34.2 & 32.2 & 92.4 & 100/90/98 \\
\bottomrule
\end{tabular}

%% file: tables/sinkshift.tex
\begin{tabular}{@{}l rrrrr rrrrr@{}}
\toprule
 & \multicolumn{5}{c}{Qwen3-8B} & \multicolumn{5}{c}{Qwen3-4B} \\ \cmidrule(lr){2-6} \cmidrule(l){7-11}
Layers & Heads & First & Sinks & Quest. & Filler & Heads & First & Sinks & Quest. & Filler \\
\midrule
1--6 & 25 & 8 & 22 & 32 & 38 & 29 & 13 & 28 & 27 & 32 \\
7--12 & 43 & 72 & 7 & 14 & 7 & 29 & 62 & 14 & 9 & 15 \\
13--18 & 120 & 63 & 13 & 39 & $-$15 & 95 & 54 & 14 & 36 & $-$4 \\
19--24 & 151 & 27 & 13 & 12 & 47 & 159 & 32 & 22 & 15 & 32 \\
25--30 & 107 & 5 & 9 & 26 & 61 & 129 & 1 & 11 & 31 & 57 \\
31--36 & 130 & $-$52 & 23 & 59 & 70 & 135 & $-$69 & 15 & 28 & 126 \\
\midrule
All retrieval & 576 & 30 & 13 & 26 & 31 & 576 & 22 & 16 & 25 & 37 \\
All streaming & 576 & 16 & 25 & 38 & 22 & 576 & 5 & 27 & 48 & 20 \\
\bottomrule
\end{tabular}

%% file: tables/sinklevel.tex
\begin{tabular}{@{}l rrr c@{}}
\toprule
 & \multicolumn{3}{c}{Sink above the best far key (nats)} & \\ \cmidrule(lr){2-4}
Model & Median & Lower quartile & Upper quartile & Sink above every far key \\
\midrule
Llama-3-8B & $+6.2$ & $+3.6$ & $+8.3$ & 96\% of heads \\
Qwen3-8B & $+1.3$ & $+0.6$ & $+3.3$ & 88\% of heads \\
OLMo-2 & $-0.7$ & $-1.4$ & $0.0$ & 24\% of heads \\
\bottomrule
\end{tabular}

%% file: tables/short.tex
\begin{tabular}{@{}lrrrrr@{}}
\toprule
Method & OLMo-2-7B & Llama-3-8B & Gemma-2-9B & Qwen3-8B & Qwen3-235B-A22B \\
\midrule
Unmodified model & 51.3 & 55.3 & 63.7 & 78.1 & 86.0 \\
\midrule
YaRN & $-$20.7 & $-$9.7 & $-$1.1 & $-$1.5 & +0.3 \\
NTK-Dynamic & 0.0 & = & +0.1 & = & 0.0 \\
Self-Extend & $-$0.4 & +0.4 & $-$0.1 & $-$0.2 & $-$0.3 \\
DPE & $-$0.1 & +0.2 & 0.0 & +0.1 & +0.2 \\
Jet-Long & 0.0 & 0.0 & 0.0 & 0.0 & 0.0 \\
ReRoPE & 0.0 & 0.0 & 0.0 & 0.0 & 0.0 \\
DCA & $-$0.1 & = & 0.0 & 0.0 & 0.0 \\
\textbf{\ours{} (ours)} & $-$0.3 & +0.1 & 0.0 & 0.0 & 0.0 \\
\bottomrule
\end{tabular}

%% file: tables/short_detail.tex
\begin{tabular}{@{}lrrrrrr@{}}
\toprule
Method & MMLU & MMLU-Pro & GSM8K & MATH-500 & HumanEval & Mean \\
\midrule
\multicolumn{7}{@{}l}{\emph{OLMo-2-7B}} \\
Unmodified model & 60.6 & 35.6 & 78.8 & 34.0 & 47.6 & 51.3 \\
YaRN & 47.2 & 14.6 & 40.7 & 22.0 & 28.7 & 30.6 \\
NTK-Dynamic & 60.6 & 35.6 & 78.8 & 34.0 & 47.6 & 51.3 \\
Self-Extend & 60.6 & 33.8 & 78.8 & 33.8 & 47.6 & 50.9 \\
DPE & 60.6 & 35.4 & 78.8 & 33.6 & 47.6 & 51.2 \\
Jet-Long & 60.6 & 35.6 & 78.8 & 34.0 & 47.6 & 51.3 \\
ReRoPE & 60.6 & 34.7 & 79.3 & 34.2 & 47.6 & 51.3 \\
DCA & 60.6 & 35.2 & 78.8 & 34.0 & 47.6 & 51.2 \\
\textbf{\ours{} (ours)} & 60.6 & 34.1 & 79.1 & 33.6 & 47.6 & 51.0 \\
\midrule
\multicolumn{7}{@{}l}{\emph{Llama-3-8B}} \\
Unmodified model & 66.8 & 41.1 & 77.2 & 30.0 & 61.6 & 55.3 \\
YaRN & 60.8 & 37.1 & 63.6 & 20.2 & 46.3 & 45.6 \\
NTK-Dynamic & = & = & = & = & = & = \\
Self-Extend & 66.7 & 41.7 & 77.6 & 30.8 & 61.6 & 55.7 \\
DPE & 66.8 & 42.1 & 77.2 & 30.0 & 61.6 & 55.5 \\
Jet-Long & 66.8 & 41.0 & 77.2 & 30.0 & 61.6 & 55.3 \\
ReRoPE & 66.8 & 41.1 & 77.2 & 30.0 & 61.6 & 55.3 \\
DCA & = & = & = & = & = & = \\
\textbf{\ours{} (ours)} & 66.7 & 41.1 & 77.4 & 30.2 & 61.6 & 55.4 \\
\midrule
\multicolumn{7}{@{}l}{\emph{Gemma-2-9B}} \\
Unmodified model & 72.3 & 52.0 & 86.7 & 46.0 & 61.6 & 63.7 \\
YaRN & 70.4 & 52.2 & 85.0 & 44.0 & 61.6 & 62.6 \\
NTK-Dynamic & 72.2 & 52.2 & 86.7 & 46.2 & 61.6 & 63.8 \\
Self-Extend & 72.2 & 51.9 & 86.7 & 45.8 & 61.6 & 63.6 \\
DPE & 72.3 & 52.8 & 86.2 & 46.0 & 61.6 & 63.8 \\
Jet-Long & 72.3 & 52.0 & 86.7 & 46.0 & 61.6 & 63.7 \\
ReRoPE & 72.3 & 52.0 & 86.7 & 46.0 & 61.6 & 63.7 \\
DCA & 72.3 & 52.0 & 86.8 & 46.0 & 61.6 & 63.7 \\
\textbf{\ours{} (ours)} & 72.3 & 52.0 & 86.7 & 46.0 & 61.6 & 63.7 \\
\midrule
\multicolumn{7}{@{}l}{\emph{Qwen3-8B}} \\
Unmodified model & 74.9 & 60.9 & 91.5 & 80.0 & 82.9 & 78.1 \\
YaRN & 74.2 & 58.8 & 89.0 & 79.0 & 81.7 & 76.5 \\
NTK-Dynamic & = & = & = & = & = & = \\
Self-Extend & 74.9 & 60.7 & 91.4 & 80.2 & 82.3 & 77.9 \\
DPE & 74.9 & 61.0 & 91.5 & 80.4 & 82.9 & 78.2 \\
Jet-Long & 74.9 & 60.7 & 91.5 & 80.2 & 82.9 & 78.1 \\
ReRoPE & 74.9 & 60.9 & 91.5 & 80.0 & 82.9 & 78.1 \\
DCA & 74.9 & 60.9 & 91.5 & 80.0 & 82.9 & 78.1 \\
\textbf{\ours{} (ours)} & 74.9 & 60.9 & 91.5 & 80.0 & 82.9 & 78.1 \\
\midrule
\multicolumn{7}{@{}l}{\emph{Qwen3-235B-A22B}} \\
Unmodified model & 86.4 & 72.8 & 95.0 & 86.0 & 89.6 & 86.0 \\
YaRN & 85.6 & 72.1 & 94.8 & 84.8 & 93.9 & 86.2 \\
NTK-Dynamic & 86.4 & 72.8 & 95.0 & 86.0 & 89.6 & 86.0 \\
Self-Extend & 86.4 & 72.6 & 95.1 & 85.2 & 89.0 & 85.7 \\
DPE & 86.4 & 73.0 & 95.0 & 86.6 & 89.6 & 86.1 \\
Jet-Long & 86.4 & 72.8 & 95.0 & 86.0 & 89.6 & 86.0 \\
ReRoPE & 86.4 & 72.8 & 95.0 & 86.0 & 89.6 & 86.0 \\
DCA & 86.4 & 72.8 & 95.0 & 86.0 & 89.6 & 86.0 \\
\textbf{\ours{} (ours)} & 86.4 & 72.8 & 95.0 & 86.0 & 89.6 & 86.0 \\
\bottomrule
\end{tabular}

%% file: tables/calib.tex
\begin{tabular}{@{}l c ccc ccc@{}}
\toprule
 & & \multicolumn{3}{c}{Qwen3-8B} & \multicolumn{3}{c}{Llama-3-8B} \\ \cmidrule(lr){3-5} \cmidrule(l){6-8}
Calibration & $c$ & Score & RULER & LME & Score & RULER & LME \\
\midrule
None & -- & 49.6 & 73.9 & 25.3 & 29.8 & 55.5 & 4.0 \\
\midrule
Whole row, around zero & 1 & 53.1 & 76.8 & 29.3 & 43.7 & 56.7 & 30.7 \\
 & 2 & 56.7 & 78.8 & 34.7 & 39.3 & 48.0 & 30.7 \\
 & 3 & 55.4 & 73.5 & 37.3 & 33.8 & 44.8 & 22.7 \\
\midrule
Far field, around zero & 1 & 52.5 & 78.3 & 26.7 & 44.9 & 59.1 & 30.7 \\
 & 2 & 42.4 & 75.5 & 9.3 & 39.6 & 55.2 & 24.0 \\
 & 3 & 24.0 & 48.1 & 0.0 & 34.1 & 53.6 & 14.7 \\
\midrule
Far field, around the sink (ours) & 1 & 55.9 & 78.4 & 33.3 & \textbf{47.1} & 56.9 & \textbf{37.3} \\
 & 2 & \textbf{61.4} & 80.1 & \textbf{42.7} & 43.2 & 49.0 & \textbf{37.3} \\
 & 3 & 58.6 & 78.5 & 38.7 & 36.7 & 45.4 & 28.0 \\
\bottomrule
\end{tabular}

%% file: tables/slowpos.tex
\begin{tabular}{@{}l rcc rcc@{}}
\toprule
 & \multicolumn{3}{c}{Llama-3-8B} & \multicolumn{3}{c}{Qwen3-8B} \\ \cmidrule(lr){2-4} \cmidrule(l){5-7}
Distance of far low-frequency bands & PPL & 128k & 256k & PPL & 128k & 256k \\
\midrule
$\Lr$ (reference) & 11.80 & 100 & 100 & 13.08 & 100 & 100 \\
random per key, beyond $\Lr$ & 11.78 & 100 & 100 & 13.06 & 100 & 100 \\
$\Lr / 2$ (inside the near field) & 12.80 & 100 & 100 & 13.14 & 100 & 100 \\
$0$ (the position of the query) & 43.54 & 100 & 100 & 15.89 & 100 & 100 \\
$-\Lr$ (ahead of the query) & 663 & 0 & 0 & 313 & 0 & 0 \\
\bottomrule
\end{tabular}

%% file: tables/niah4.tex
\begin{tabular}{@{}l cccc cccc@{}}
\toprule
Method & 8k & 16k & 32k & 64k & 128k & 256k & 512k & 1M \\
\midrule
\multicolumn{9}{@{}l}{\emph{OLMo-2-7B}} \\
YaRN $\times32$ & 0/0 & 0/0 & 0/0 & 0/0 & 0/0 & 0/0 & -- & -- \\
NTK-Dynamic $\times32$ & 20/30 & 0/0 & 0/0 & 0/0 & 0/0 & 0/0 & -- & -- \\
Self-Extend & 100/100 & 45/70 & 0/0 & 0/0 & 0/0 & 0/0 & -- & -- \\
DPE & 75/95 & 30/60 & 0/0 & 0/0 & 0/0 & 0/0 & -- & -- \\
Jet-Long & 95/100 & 0/0 & 0/0 & 0/0 & 0/0 & 0/0 & -- & -- \\
ReRoPE & 100/100 & 85/90 & 80/75 & 15/40 & 10/20 & 0/0 & -- & -- \\
DCA & 70/100 & 50/85 & 30/40 & 0/0 & 0/0 & 0/0 & -- & -- \\
\textbf{\ours{} (ours)} & 85/100 & 75/100 & 65/90 & 45/70 & 35/35 & 20/20 & 0/5 & 0/10 \\
\midrule
\multicolumn{9}{@{}l}{\emph{Llama-3-8B}} \\
YaRN $\times16$ & 100/100 & 95/100 & 95/95 & 70/80 & 0/0 & 0/0 & 0/0 & 0/0 \\
NTK-Dynamic $\times16$ & 100/100 & 100/100 & 95/100 & 25/30 & 0/0 & 0/0 & 0/0 & 0/0 \\
Self-Extend & 100/100 & 100/100 & 95/100 & 95/100 & 85/75 & 0/0 & 0/0 & 0/0 \\
DPE & 100/100 & 100/100 & 95/100 & 100/100 & 95/100 & 0/0 & 0/0 & 0/0 \\
Jet-Long & 100/100 & 95/100 & 100/100 & 100/100 & 75/80 & 0/0 & 0/0 & 0/0 \\
ReRoPE & 100/100 & 100/100 & 100/100 & 100/100 & 90/95 & 0/0 & 0/0 & 0/0 \\
DCA & 100/100 & 95/100 & 100/100 & 50/55 & 40/60 & 0/15 & 0/0 & 0/0 \\
\textbf{\ours{} (ours)} & 100/100 & 100/100 & 95/100 & 95/100 & 100/100 & 90/100 & 85/90 & 15/20 \\
\midrule
\multicolumn{9}{@{}l}{\emph{Gemma-2-9B}} \\
YaRN $\times16$ & 75/55 & 5/5 & 0/5 & 10/25 & 10/5 & 0/0 & 0/0 & 0/0 \\
NTK-Dynamic $\times16$ & 100/100 & 0/0 & 0/0 & 0/0 & 0/0 & 0/0 & 0/0 & 0/0 \\
Self-Extend & 45/45 & 20/15 & 0/10 & 10/20 & 0/0 & 0/0 & 0/0 & 0/0 \\
DPE & 60/65 & 45/45 & 0/15 & 0/0 & 0/0 & 0/0 & 0/0 & 0/0 \\
Jet-Long & 100/100 & 95/95 & 40/50 & 35/30 & 5/10 & 0/0 & 0/0 & 0/0 \\
ReRoPE & 100/95 & 95/85 & 50/60 & 20/25 & 0/0 & 0/0 & 0/0 & 0/0 \\
DCA & 100/100 & 75/70 & 45/40 & 15/30 & 15/15 & 5/5 & 0/0 & 0/0 \\
\textbf{\ours{} (ours)} & 100/90 & 95/80 & 75/80 & 25/40 & 0/30 & 0/5 & 0/0 & 0/0 \\
\midrule
\multicolumn{9}{@{}l}{\emph{Jet-Nemotron-4B}} \\
YaRN $\times4$ & 100/90 & 100/95 & 75/75 & 60/50 & 25/10 & 0/0 & 0/0 & 0/0 \\
NTK-Dynamic $\times4$ & 95/90 & 90/75 & 55/30 & 30/15 & 0/0 & 0/0 & 0/0 & 0/0 \\
Self-Extend & 95/80 & 80/80 & 70/50 & 15/5 & 5/0 & 0/0 & 0/0 & 0/0 \\
DPE & 100/90 & 90/90 & 70/70 & 10/25 & 0/0 & 0/0 & 0/0 & 0/0 \\
Jet-Long & 95/90 & 90/75 & 55/30 & 10/10 & 10/0 & 0/0 & 0/0 & 0/0 \\
ReRoPE & 95/95 & 85/80 & 85/85 & 65/50 & 35/20 & 20/15 & 15/0 & 5/0 \\
DCA & 95/90 & 90/75 & 85/65 & 30/30 & 0/5 & 0/5 & 0/0 & 0/0 \\
\textbf{\ours{} (ours)} & 95/90 & 85/75 & 75/65 & 40/45 & 35/30 & 15/10 & 10/10 & 5/5 \\
\midrule
\multicolumn{9}{@{}l}{\emph{Qwen3-8B}} \\
YaRN $\times4$ & 100/100 & 100/100 & 100/100 & 95/100 & 95/100 & 10/85 & 0/0 & 0/0 \\
NTK-Dynamic $\times4$ & 95/100 & 100/100 & 100/100 & 90/100 & 65/100 & 5/10 & 0/0 & 0/0 \\
Self-Extend & 95/100 & 100/100 & 90/100 & 95/100 & 65/100 & 35/90 & 0/0 & 0/0 \\
DPE & 100/100 & 95/100 & 95/100 & 95/100 & 90/95 & 45/70 & 0/0 & 0/0 \\
Jet-Long & 95/100 & 100/100 & 100/100 & 100/100 & 85/100 & 15/65 & 0/0 & 0/0 \\
ReRoPE & 95/100 & 100/100 & 100/100 & 85/100 & 95/100 & 45/100 & 15/75 & 5/50 \\
DCA & 95/100 & 100/100 & 95/100 & 90/100 & 70/100 & 20/90 & 0/15 & 0/0 \\
\textbf{\ours{} (ours)} & 100/100 & 100/100 & 100/100 & 100/100 & 90/100 & 80/100 & 45/100 & 25/80 \\
\midrule
\multicolumn{9}{@{}l}{\emph{Qwen3-235B-A22B}} \\
YaRN $\times4$ & -- & -- & 100/100 & 100/100 & 95/100 & 80/95 & 0/0 & -- \\
NTK-Dynamic $\times4$ & -- & -- & 100/100 & 100/100 & 50/100 & 5/15 & 0/0 & -- \\
Self-Extend & -- & -- & 100/100 & 100/100 & 90/100 & 80/100 & 20/20 & -- \\
DPE & -- & -- & 100/100 & 100/100 & 100/100 & 85/100 & 0/0 & -- \\
Jet-Long & -- & -- & 100/100 & 100/100 & 95/100 & 60/95 & 0/0 & -- \\
ReRoPE & -- & -- & 100/100 & 100/100 & 95/100 & 95/100 & 100/100 & -- \\
DCA & -- & -- & 100/100 & 100/100 & 85/100 & 45/100 & 20/60 & -- \\
\textbf{\ours{} (ours)} & -- & -- & 100/100 & 100/100 & 100/100 & 95/100 & 90/100 & 50/100 \\
\bottomrule
\end{tabular}

%% file: tables/passkey.tex
\begin{tabular}{@{}l ccccccccc@{}}
\toprule
Method & 16k & 32k & 64k & 128k & 256k & 512k & 1M & 2M & 4M \\
\midrule
\multicolumn{10}{@{}l}{\emph{OLMo-2-7B}} \\
YaRN $\times32$ & -- & -- & -- & -- & -- & -- & -- & -- & -- \\
NTK-Dynamic $\times32$ & -- & -- & -- & -- & -- & -- & -- & -- & -- \\
Self-Extend & 7/9 & 0/9 & -- & -- & -- & -- & -- & -- & -- \\
DPE & 9/9 & 0/9 & -- & -- & -- & -- & -- & -- & -- \\
Jet-Long & 9/9 & 1/9 & -- & -- & -- & -- & -- & -- & -- \\
ReRoPE & 9/9 & 9/9 & 9/9 & 9/9 & 9/9 & 9/9 & 9/9 & 9/9 & 9/9 \\
DCA & 9/9 & 9/9 & 9/9 & 6/9 & 0/9 & -- & -- & -- & -- \\
\textbf{\ours{} (ours)} & 9/9 & 9/9 & 9/9 & 9/9 & 9/9 & 9/9 & 9/9 & 9/9 & 9/9 \\
\midrule
\multicolumn{10}{@{}l}{\emph{Llama-3-8B}} \\
YaRN $\times16$ & 9/9 & 9/9 & 9/9 & 3/9 & -- & -- & -- & -- & -- \\
NTK-Dynamic $\times16$ & 9/9 & 9/9 & 9/9 & 9/9 & 3/9 & -- & -- & -- & -- \\
Self-Extend & 9/9 & 9/9 & 9/9 & 9/9 & 0/9 & -- & -- & -- & -- \\
DPE & 9/9 & 9/9 & 9/9 & 9/9 & 0/9 & -- & -- & -- & -- \\
Jet-Long & 9/9 & 9/9 & 9/9 & 9/9 & 5/9 & 0/9 & -- & -- & -- \\
ReRoPE & 9/9 & 9/9 & 9/9 & 9/9 & 9/9 & 6/9 & 0/9 & -- & -- \\
DCA & 9/9 & 9/9 & 9/9 & 9/9 & 9/9 & 6/9 & 3/9 & -- & -- \\
\textbf{\ours{} (ours)} & 9/9 & 9/9 & 9/9 & 9/9 & 9/9 & 9/9 & 9/9 & 9/9 & 9/9 \\
\midrule
\multicolumn{10}{@{}l}{\emph{Gemma-2-9B}} \\
YaRN $\times16$ & 5/9 & 8/9 & 9/9 & 8/9 & 0/9 & -- & -- & -- & -- \\
NTK-Dynamic $\times16$ & 5/9 & 5/9 & 3/9 & -- & -- & -- & -- & -- & -- \\
Self-Extend & 7/9 & 7/9 & 7/9 & 9/9 & 0/9 & -- & -- & -- & -- \\
DPE & 8/9 & 5/9 & 0/9 & -- & -- & -- & -- & -- & -- \\
Jet-Long & 9/9 & 9/9 & 9/9 & 9/9 & 9/9 & 8/9 & 4/9 & -- & -- \\
ReRoPE & 9/9 & 9/9 & 9/9 & 9/9 & 9/9 & 9/9 & 9/9 & 9/9 & 9/9 \\
DCA & 8/9 & 9/9 & 9/9 & 8/9 & 8/9 & 7/9 & 6/9 & 6/9 & 5/9 \\
\textbf{\ours{} (ours)} & 9/9 & 9/9 & 9/9 & 9/9 & 9/9 & 9/9 & 9/9 & 9/9 & 9/9 \\
\midrule
\multicolumn{10}{@{}l}{\emph{Jet-Nemotron-4B}} \\
YaRN $\times4$ & -- & -- & 9/9 & 9/9 & 3/9 & -- & -- & -- & -- \\
NTK-Dynamic $\times4$ & -- & -- & 9/9 & 9/9 & 9/9 & 9/9 & 6/9 & 4/9 & -- \\
Self-Extend & -- & -- & 9/9 & 9/9 & 3/9 & -- & -- & -- & -- \\
DPE & -- & -- & 9/9 & 9/9 & 9/9 & 4/9 & -- & -- & -- \\
Jet-Long & -- & -- & 9/9 & 9/9 & 9/9 & 9/9 & 9/9 & 8/9 & 7/9 \\
ReRoPE & -- & -- & 9/9 & 9/9 & 9/9 & 9/9 & 9/9 & 9/9 & 9/9 \\
DCA & -- & -- & 9/9 & 9/9 & 9/9 & 9/9 & 9/9 & 7/9 & 6/9 \\
\textbf{\ours{} (ours)} & -- & -- & 9/9 & 9/9 & 9/9 & 9/9 & 9/9 & 9/9 & 9/9 \\
\midrule
\multicolumn{10}{@{}l}{\emph{Qwen3-8B}} \\
YaRN $\times4$ & 9/9 & 9/9 & 9/9 & 9/9 & 9/9 & 0/9 & -- & -- & -- \\
NTK-Dynamic $\times4$ & 9/9 & 9/9 & 9/9 & 9/9 & 9/9 & 2/9 & -- & -- & -- \\
Self-Extend & 9/9 & 9/9 & 9/9 & 9/9 & 9/9 & 9/9 & 0/9 & -- & -- \\
DPE & 9/9 & 9/9 & 9/9 & 9/9 & 9/9 & 0/9 & -- & -- & -- \\
Jet-Long & 9/9 & 9/9 & 9/9 & 9/9 & 9/9 & 6/9 & 5/9 & 3/9 & -- \\
ReRoPE & 9/9 & 9/9 & 9/9 & 9/9 & 9/9 & 9/9 & 9/9 & 9/9 & 9/9 \\
DCA & 9/9 & 9/9 & 9/9 & 9/9 & 9/9 & 9/9 & 9/9 & 9/9 & 1/9 \\
\textbf{\ours{} (ours)} & 9/9 & 9/9 & 9/9 & 9/9 & 9/9 & 9/9 & 9/9 & 9/9 & 9/9 \\
\midrule
\multicolumn{10}{@{}l}{\emph{Qwen3-235B-A22B}} \\
YaRN $\times4$ & -- & -- & 9/9 & 9/9 & 9/9 & 9/9 & 0/9 & -- & -- \\
NTK-Dynamic $\times4$ & -- & -- & 9/9 & 9/9 & 9/9 & 6/9 & 0/9 & -- & -- \\
Self-Extend & -- & -- & 9/9 & 9/9 & 9/9 & 9/9 & 2/9 & -- & -- \\
DPE & -- & -- & 9/9 & 9/9 & 9/9 & 9/9 & 0/9 & -- & -- \\
Jet-Long & -- & -- & 9/9 & 9/9 & 9/9 & 9/9 & 9/9 & 0/6 & -- \\
ReRoPE & -- & -- & 9/9 & 9/9 & 9/9 & 9/9 & 9/9 & 6/6 & 3/3 \\
DCA & -- & -- & 9/9 & 9/9 & 9/9 & 9/9 & 9/9 & 6/6 & 0/3 \\
\textbf{\ours{} (ours)} & -- & -- & 9/9 & 9/9 & 9/9 & 9/9 & 9/9 & 6/6 & 3/3 \\
\bottomrule
\end{tabular}

%% file: tables/ruler.tex
\begin{tabular}{@{}l c cccc c@{}}
\toprule
Method & Avg. & NIAH & VT & Agg. & QA & Multi-key 1/2/3 \\
\midrule
\multicolumn{7}{@{}l}{\emph{OLMo-2-7B}} \\
YaRN $\times32$ & 0.6 & 0.0 & 0.0 & 0.0 & 4.0 & 0/0/0 \\
NTK-Dynamic $\times32$ & 0.0 & 0.0 & 0.0 & 0.1 & 0.0 & 0/0/0 \\
Self-Extend & 0.3 & 0.0 & 0.0 & 1.9 & 0.0 & 0/0/0 \\
DPE & 0.0 & 0.0 & 0.0 & 0.0 & 0.0 & 0/0/0 \\
Jet-Long & 1.4 & 0.0 & 0.0 & 8.0 & 1.0 & 0/0/0 \\
ReRoPE & 47.3 & 53.0 & 74.8 & 30.4 & 28.0 & 40/28/2 \\
DCA & 12.4 & 8.5 & 46.0 & 20.3 & 3.0 & 0/0/0 \\
\textbf{\ours{} (ours)} & 52.5 & 65.9 & 23.2 & 27.1 & 39.0 & 66/44/0 \\
\midrule
\multicolumn{7}{@{}l}{\emph{Llama-3-8B}} \\
\emph{Llama-3.1 native} & 77.0 & 91.7 & 75.6 & 38.0 & 58.0 & 100/82/60 \\
YaRN $\times16$ & 14.3 & 17.3 & 5.6 & 19.0 & 2.0 & 10/0/0 \\
NTK-Dynamic $\times16$ & 16.1 & 18.4 & 22.0 & 20.0 & 0.0 & 16/0/0 \\
Self-Extend & 58.1 & 67.8 & 45.6 & 41.3 & 42.0 & 56/4/6 \\
DPE & 60.3 & 70.6 & 58.8 & 38.3 & 42.0 & 76/0/2 \\
Jet-Long & 50.3 & 62.9 & 8.0 & 34.7 & 37.0 & 62/2/0 \\
ReRoPE & 51.6 & 61.1 & 44.8 & 40.3 & 28.0 & 24/0/2 \\
DCA & 46.6 & 49.7 & 45.6 & 42.7 & 39.0 & 40/12/2 \\
\textbf{\ours{} (ours)} & 55.9 & 66.1 & 11.6 & 40.9 & 52.0 & 74/8/2 \\
\midrule
\multicolumn{7}{@{}l}{\emph{Gemma-2-9B}} \\
YaRN $\times16$ & 15.9 & 10.3 & 1.6 & 46.1 & 15.0 & 14/2/0 \\
NTK-Dynamic $\times16$ & 8.9 & 1.2 & 0.0 & 39.0 & 14.0 & 2/0/0 \\
Self-Extend & 27.3 & 27.6 & 4.8 & 46.8 & 18.0 & 20/2/0 \\
DPE & 0.0 & 0.0 & 0.0 & 0.0 & 0.0 & 0/0/0 \\
Jet-Long & 23.9 & 21.7 & 6.8 & 47.5 & 18.0 & 28/2/0 \\
ReRoPE & 27.5 & 30.8 & 1.2 & 42.7 & 12.0 & 14/2/0 \\
DCA & 24.3 & 19.6 & 10.8 & 49.5 & 25.0 & 24/2/0 \\
\textbf{\ours{} (ours)} & 38.8 & 46.9 & 2.8 & 45.8 & 17.0 & 22/2/4 \\
\midrule
\multicolumn{7}{@{}l}{\emph{Jet-Nemotron-4B}} \\
YaRN $\times4$ & 37.8 & 48.2 & 24.0 & 22.9 & 18.0 & 54/10/2 \\
NTK-Dynamic $\times4$ & 29.3 & 37.7 & 0.8 & 21.1 & 18.0 & 42/6/0 \\
Self-Extend & 28.5 & 36.4 & 0.8 & 21.3 & 18.0 & 34/2/0 \\
DPE & 30.9 & 38.9 & 2.4 & 26.1 & 18.0 & 32/4/4 \\
Jet-Long & 29.0 & 37.2 & 1.2 & 21.8 & 17.0 & 30/10/0 \\
ReRoPE & 38.0 & 53.6 & 8.0 & 7.4 & 21.0 & 38/4/4 \\
DCA & 32.8 & 43.2 & 3.6 & 22.4 & 16.0 & 44/6/2 \\
\textbf{\ours{} (ours)} & 38.4 & 54.0 & 9.6 & 15.1 & 14.0 & 44/6/0 \\
\midrule
\multicolumn{7}{@{}l}{\emph{Qwen3-8B}} \\
YaRN $\times4$ & 71.7 & 81.5 & 87.6 & 53.0 & 43.0 & 82/68/16 \\
NTK-Dynamic $\times4$ & 74.6 & 84.2 & 100.0 & 58.0 & 40.0 & 100/60/24 \\
Self-Extend & 79.5 & 90.9 & 99.6 & 60.3 & 43.0 & 100/84/46 \\
DPE & 76.9 & 89.4 & 98.8 & 50.0 & 43.0 & 100/80/40 \\
Jet-Long & 79.9 & 90.7 & 100.0 & 64.6 & 42.0 & 100/88/40 \\
ReRoPE & 73.0 & 83.5 & 85.2 & 54.9 & 43.0 & 94/64/26 \\
DCA & 69.4 & 81.0 & 85.2 & 49.6 & 35.0 & 70/68/20 \\
\textbf{\ours{} (ours)} & 79.9 & 89.6 & 86.0 & 65.8 & 52.0 & 98/82/50 \\
\midrule
\multicolumn{7}{@{}l}{\emph{Qwen3-235B-A22B}} \\
YaRN $\times4$ & 85.1 & 94.1 & 100.0 & 68.8 & 58.0 & 98/90/76 \\
NTK-Dynamic $\times4$ & 83.1 & 92.6 & 100.0 & 70.6 & 49.0 & 98/92/54 \\
Self-Extend & 86.7 & 98.8 & 100.0 & 60.9 & 58.0 & 100/96/94 \\
DPE & 82.9 & 96.2 & 100.0 & 53.1 & 51.0 & 100/92/78 \\
Jet-Long & 87.9 & 98.4 & 100.0 & 68.8 & 59.0 & 100/100/88 \\
ReRoPE & 79.6 & 87.6 & 84.4 & 64.9 & 60.0 & 92/92/32 \\
DCA & 82.5 & 93.5 & 95.6 & 60.2 & 54.0 & 98/84/72 \\
\textbf{\ours{} (ours)} & 83.5 & 91.2 & 98.0 & 67.1 & 62.0 & 98/88/50 \\
\bottomrule
\end{tabular}

%% file: tables/lme.tex
\begin{tabular}{@{}l c ccccccc@{}}
\toprule
Method & All & SS-user & SS-assist. & SS-pref. & Multi & Update & Temporal & Abst. \\
\midrule
\multicolumn{9}{@{}l}{\emph{OLMo-2-7B}} \\
YaRN $\times32$ & 6.0 & 6 & 5 & 0 & 7 & 8 & 6 & 83 \\
NTK-Dynamic $\times32$ & 1.8 & 0 & 0 & 0 & 2 & 4 & 3 & 23 \\
Self-Extend & 0.2 & 0 & 0 & 0 & 0 & 1 & 0 & 0 \\
DPE & 0.0 & 0 & 0 & 0 & 0 & 0 & 0 & 0 \\
Jet-Long & 0.2 & 0 & 0 & 0 & 0 & 0 & 1 & 0 \\
ReRoPE & 35.6 & 53 & 43 & 20 & 19 & 64 & 27 & 13 \\
DCA & 0.0 & 0 & 0 & 0 & 0 & 0 & 0 & 0 \\
\textbf{\ours{} (ours)} & 35.0 & 64 & 55 & 27 & 14 & 53 & 24 & 13 \\
\midrule
\multicolumn{9}{@{}l}{\emph{Llama-3-8B}} \\
\emph{Llama-3.1 native} & 48.6 & 70 & 84 & 3 & 29 & 73 & 38 & 67 \\
YaRN $\times16$ & 7.8 & 1 & 12 & 10 & 5 & 14 & 8 & 37 \\
NTK-Dynamic $\times16$ & 8.8 & 10 & 16 & 0 & 5 & 21 & 4 & 27 \\
Self-Extend & 14.4 & 11 & 29 & 7 & 11 & 33 & 5 & 83 \\
DPE & 13.2 & 11 & 23 & 7 & 9 & 31 & 5 & 73 \\
Jet-Long & 8.4 & 10 & 11 & 7 & 8 & 14 & 4 & 83 \\
ReRoPE & 6.6 & 9 & 5 & 3 & 6 & 13 & 4 & 80 \\
DCA & 13.2 & 13 & 14 & 7 & 8 & 31 & 9 & 97 \\
\textbf{\ours{} (ours)} & 37.6 & 71 & 52 & 3 & 18 & 67 & 24 & 73 \\
\midrule
\multicolumn{9}{@{}l}{\emph{Gemma-2-9B}} \\
YaRN $\times16$ & 16.2 & 17 & 32 & 3 & 11 & 21 & 14 & 87 \\
NTK-Dynamic $\times16$ & 9.2 & 7 & 20 & 0 & 8 & 15 & 5 & 77 \\
Self-Extend & 15.6 & 17 & 29 & 0 & 10 & 22 & 15 & 87 \\
DPE & 4.8 & 7 & 0 & 0 & 7 & 5 & 5 & 80 \\
Jet-Long & 14.8 & 14 & 23 & 3 & 11 & 24 & 12 & 83 \\
ReRoPE & 27.2 & 37 & 54 & 3 & 13 & 40 & 23 & 73 \\
DCA & 19.4 & 17 & 38 & 0 & 12 & 28 & 20 & 80 \\
\textbf{\ours{} (ours)} & 27.8 & 39 & 55 & 3 & 16 & 37 & 23 & 80 \\
\midrule
\multicolumn{9}{@{}l}{\emph{Jet-Nemotron-4B}} \\
YaRN $\times4$ & 19.2 & 23 & 23 & 0 & 11 & 40 & 16 & 23 \\
NTK-Dynamic $\times4$ & 15.0 & 13 & 21 & 0 & 8 & 31 & 14 & 30 \\
Self-Extend & 14.4 & 11 & 29 & 0 & 6 & 29 & 13 & 27 \\
DPE & 14.2 & 10 & 20 & 0 & 8 & 26 & 17 & 23 \\
Jet-Long & 15.6 & 17 & 23 & 0 & 8 & 31 & 14 & 27 \\
ReRoPE & 23.8 & 36 & 39 & 0 & 17 & 33 & 17 & 17 \\
DCA & 17.6 & 16 & 29 & 0 & 10 & 32 & 17 & 20 \\
\textbf{\ours{} (ours)} & 20.2 & 30 & 34 & 0 & 11 & 31 & 17 & 20 \\
\midrule
\multicolumn{9}{@{}l}{\emph{Qwen3-8B}} \\
YaRN $\times4$ & 47.2 & 81 & 80 & 17 & 29 & 65 & 30 & 43 \\
NTK-Dynamic $\times4$ & 42.0 & 64 & 84 & 20 & 20 & 65 & 26 & 40 \\
Self-Extend & 42.0 & 69 & 84 & 13 & 20 & 60 & 28 & 40 \\
DPE & 43.2 & 63 & 88 & 7 & 22 & 69 & 29 & 37 \\
Jet-Long & 40.8 & 61 & 77 & 13 & 20 & 65 & 28 & 40 \\
ReRoPE & 46.6 & 73 & 82 & 17 & 27 & 65 & 33 & 53 \\
DCA & 39.2 & 59 & 79 & 3 & 23 & 60 & 24 & 47 \\
\textbf{\ours{} (ours)} & 47.4 & 73 & 86 & 20 & 32 & 62 & 31 & 57 \\
\midrule
\multicolumn{9}{@{}l}{\emph{Qwen3-235B-A22B}} \\
YaRN $\times4$ & 55.2 & 84 & 89 & 20 & 43 & 65 & 40 & 27 \\
NTK-Dynamic $\times4$ & 50.6 & 77 & 86 & 10 & 34 & 65 & 39 & 40 \\
Self-Extend & 60.0 & 86 & 89 & 17 & 47 & 72 & 50 & 33 \\
DPE & 60.0 & 84 & 93 & 27 & 47 & 69 & 49 & 23 \\
Jet-Long & 55.0 & 81 & 96 & 23 & 37 & 73 & 38 & 37 \\
ReRoPE & 56.6 & 86 & 88 & 23 & 44 & 68 & 42 & 43 \\
DCA & 54.0 & 81 & 88 & 20 & 36 & 67 & 44 & 33 \\
\textbf{\ours{} (ours)} & 59.8 & 89 & 88 & 27 & 52 & 71 & 42 & 37 \\
\bottomrule
\end{tabular}

%% file: tables/ib.tex
\begin{tabular}{@{}l ccccccc c@{}}
\toprule
Method & En.MC & En.QA & En.Sum & En.Dia & Debug & Math & KV & Avg. \\
\midrule
\multicolumn{9}{@{}l}{\emph{OLMo-2-7B}} \\
YaRN $\times32$ & 0.0 & 0.9 & 1.9 & 0.0 & 0.0 & 0.0 & 0.0 & 0.4 \\
NTK-Dynamic $\times32$ & 0.0 & 0.0 & 0.3 & 0.0 & 0.0 & 0.0 & 0.0 & 0.0 \\
Self-Extend & 1.0 & 0.6 & 12.7 & 0.0 & 0.0 & 0.0 & 0.0 & 2.1 \\
DPE & 1.0 & 0.9 & 11.5 & 0.0 & 5.0 & 0.0 & 0.0 & 2.6 \\
Jet-Long & 1.0 & 0.8 & 10.2 & 1.0 & 0.0 & 0.0 & 0.0 & 1.9 \\
ReRoPE & 44.0 & 9.4 & 19.5 & 9.0 & 9.0 & 36.0 & 0.0 & 18.1 \\
DCA & 3.0 & 0.7 & 6.0 & 1.0 & 0.0 & 28.0 & 0.0 & 5.5 \\
\textbf{\ours{} (ours)} & 60.0 & 19.5 & 23.1 & 2.0 & 21.0 & 31.0 & 1.0 & 22.5 \\
\midrule
\multicolumn{9}{@{}l}{\emph{Llama-3-8B}} \\
\emph{Llama-3.1 native} & 64.0 & 29.0 & 31.7 & 17.0 & 29.0 & 52.0 & 44.0 & 38.1 \\
YaRN $\times16$ & 21.0 & 6.7 & 10.6 & 9.0 & 11.0 & 34.0 & 0.0 & 13.2 \\
NTK-Dynamic $\times16$ & 17.0 & 4.1 & 7.9 & 6.0 & 14.0 & 0.0 & 0.0 & 7.0 \\
Self-Extend & 37.0 & 4.1 & 20.9 & 8.0 & 17.0 & 0.0 & 0.0 & 12.4 \\
DPE & 44.0 & 8.4 & 22.3 & 13.0 & 20.0 & 0.0 & 0.0 & 15.4 \\
Jet-Long & 45.0 & 12.4 & 20.7 & 7.0 & 11.0 & 32.0 & 2.0 & 18.6 \\
ReRoPE & 25.0 & 4.8 & 22.3 & 7.0 & 5.0 & 0.0 & 0.0 & 9.2 \\
DCA & 62.0 & 12.2 & 25.1 & 5.0 & 33.0 & 43.0 & 1.0 & 25.9 \\
\textbf{\ours{} (ours)} & 54.0 & 15.9 & 28.4 & 8.0 & 28.0 & 57.0 & 0.0 & 27.3 \\
\midrule
\multicolumn{9}{@{}l}{\emph{Gemma-2-9B}} \\
YaRN $\times16$ & 60.0 & 23.1 & 26.6 & 6.0 & 12.0 & 55.0 & 0.0 & 26.1 \\
NTK-Dynamic $\times16$ & 47.0 & 13.2 & 19.4 & 4.0 & 3.0 & 51.0 & 0.0 & 19.6 \\
Self-Extend & 64.0 & 25.0 & 23.4 & 6.0 & 2.0 & 57.0 & 0.0 & 25.3 \\
DPE & 0.0 & 0.1 & 0.8 & 0.0 & 0.0 & 0.0 & 0.0 & 0.1 \\
Jet-Long & 57.0 & 24.2 & 14.7 & 10.0 & 28.0 & 52.0 & 0.0 & 26.6 \\
ReRoPE & 60.0 & 25.8 & 21.8 & 8.0 & 7.0 & 54.0 & 0.0 & 25.2 \\
DCA & 64.0 & 24.5 & 23.4 & 4.0 & 11.0 & 52.0 & 0.0 & 25.5 \\
\textbf{\ours{} (ours)} & 65.0 & 25.3 & 23.1 & 5.0 & 0.0 & 57.0 & 0.0 & 25.1 \\
\midrule
\multicolumn{9}{@{}l}{\emph{Jet-Nemotron-4B}} \\
YaRN $\times4$ & 58.0 & 17.1 & 15.5 & 3.0 & 36.0 & 54.0 & 0.0 & 26.2 \\
NTK-Dynamic $\times4$ & 54.0 & 13.7 & 14.9 & 2.0 & 38.0 & 58.0 & 0.0 & 25.8 \\
Self-Extend & 57.0 & 12.0 & 14.5 & 3.0 & 35.0 & 53.0 & 0.0 & 24.9 \\
DPE & 52.0 & 13.8 & 14.2 & 4.0 & 36.0 & 66.0 & 0.0 & 26.6 \\
Jet-Long & 55.0 & 12.7 & 14.8 & 6.0 & 35.0 & 50.0 & 0.0 & 24.8 \\
ReRoPE & 52.0 & 19.5 & 15.0 & 7.0 & 33.0 & 58.0 & 0.0 & 26.4 \\
DCA & 53.0 & 14.4 & 14.5 & 4.0 & 36.0 & 53.0 & 0.0 & 25.0 \\
\textbf{\ours{} (ours)} & 55.0 & 18.2 & 15.2 & 6.0 & 31.0 & 63.0 & 0.0 & 26.9 \\
\midrule
\multicolumn{9}{@{}l}{\emph{Qwen3-8B}} \\
YaRN $\times4$ & 69.0 & 17.5 & 32.4 & 13.0 & 0.0 & 58.0 & 5.0 & 27.8 \\
NTK-Dynamic $\times4$ & 65.0 & 21.0 & 30.2 & 12.0 & 1.0 & 51.0 & 0.0 & 25.7 \\
Self-Extend & 71.0 & 23.3 & 31.9 & 19.0 & 1.0 & 52.0 & 47.0 & 35.0 \\
DPE & 70.0 & 21.4 & 31.4 & 15.0 & 1.0 & 51.0 & 28.0 & 31.1 \\
Jet-Long & 68.0 & 20.2 & 31.3 & 12.0 & 0.0 & 55.0 & 39.0 & 32.2 \\
ReRoPE & 70.0 & 22.0 & 30.6 & 7.0 & 0.0 & 53.0 & 6.0 & 26.9 \\
DCA & 72.0 & 19.0 & 30.3 & 10.0 & 2.0 & 51.0 & 16.0 & 28.6 \\
\textbf{\ours{} (ours)} & 75.0 & 25.1 & 32.8 & 10.0 & 0.0 & 58.0 & 29.0 & 32.8 \\
\midrule
\multicolumn{9}{@{}l}{\emph{Qwen3-235B-A22B}} \\
YaRN $\times4$ & 83.0 & 18.8 & 35.6 & 29.0 & 0.0 & 61.0 & 0.0 & 32.5 \\
NTK-Dynamic $\times4$ & 86.0 & 15.8 & 32.5 & 30.0 & 0.0 & 59.0 & 0.0 & 31.9 \\
Self-Extend & 82.0 & 19.5 & 33.4 & 44.0 & 0.0 & 66.0 & 0.0 & 35.0 \\
DPE & 82.0 & 19.8 & 33.4 & 38.0 & 1.0 & 64.0 & 0.0 & 34.0 \\
Jet-Long & 82.0 & 18.2 & 32.8 & 33.0 & 0.0 & 70.0 & 0.0 & 33.7 \\
ReRoPE & 79.0 & 19.2 & 33.6 & 35.0 & 1.0 & 72.0 & 0.0 & 34.2 \\
DCA & 81.0 & 17.3 & 33.0 & 37.0 & 2.0 & 59.0 & 0.0 & 32.8 \\
\textbf{\ours{} (ours)} & 83.0 & 19.9 & 33.8 & 39.0 & 0.0 & 86.0 & 0.0 & 37.4 \\
\bottomrule
\end{tabular}

%% file: tables/helmet.tex
\begin{tabular}{@{}l ccccccc c@{}}
\toprule
Method & Recall & RAG & ICL & Cite & Re-rank & LongQA & Summ & Avg. \\
\midrule
\multicolumn{9}{@{}l}{\emph{OLMo-2-7B}} \\
YaRN $\times32$ & 0.0 & 0.5 & 1.3 & 0.2 & 0.0 & 3.8 & 0.0 & 0.8 \\
NTK-Dynamic $\times32$ & 0.0 & 1.6 & 0.7 & 0.9 & 0.0 & 7.0 & 0.0 & 1.5 \\
Self-Extend & 0.0 & 1.0 & 0.1 & 0.0 & 0.0 & 0.8 & 0.0 & 0.3 \\
DPE & 0.0 & 0.7 & 0.0 & 0.0 & 0.0 & 1.2 & 0.0 & 0.3 \\
Jet-Long & 0.0 & 0.6 & 3.6 & 0.0 & 0.0 & 4.6 & 0.0 & 1.3 \\
ReRoPE & 23.1 & 35.3 & \textbf{79.3} & 6.1 & 1.7 & 22.4 & 21.6 & 27.1 \\
DCA & 0.0 & 1.4 & 24.5 & 0.2 & 0.0 & 1.6 & 0.1 & 4.0 \\
\textbf{\ours{} (ours)} & \textbf{33.9} & \textbf{45.5} & 73.3 & \textbf{11.2} & \textbf{2.3} & \textbf{42.7} & \textbf{26.1} & \textbf{33.6} \\
\midrule
\multicolumn{9}{@{}l}{\emph{Llama-3-8B}} \\
YaRN $\times16$ & 10.1 & 22.0 & 58.2 & 0.3 & 2.5 & 14.8 & 15.1 & 17.6 \\
NTK-Dynamic $\times16$ & 5.8 & 14.8 & 68.6 & 1.4 & 1.1 & 11.2 & 11.3 & 16.3 \\
Self-Extend & \textbf{34.2} & 45.2 & 85.4 & 0.3 & 6.2 & 20.3 & 23.3 & 30.7 \\
DPE & 30.6 & 46.3 & 85.6 & 0.1 & 6.8 & 22.2 & 23.5 & 30.7 \\
Jet-Long & 26.2 & 44.7 & 78.4 & 2.5 & 7.2 & 26.4 & 22.5 & 29.7 \\
ReRoPE & 29.2 & 42.2 & 86.0 & 0.1 & 6.2 & 20.6 & 20.3 & 29.3 \\
DCA & 26.8 & 51.8 & \textbf{86.2} & 0.5 & 5.1 & 25.5 & 24.9 & 31.5 \\
\textbf{\ours{} (ours)} & 33.1 & \textbf{56.1} & 83.9 & \textbf{5.6} & \textbf{14.0} & \textbf{42.5} & \textbf{32.0} & \textbf{38.2} \\
\midrule
\multicolumn{9}{@{}l}{\emph{Gemma-2-9B}} \\
YaRN $\times16$ & 4.1 & \textbf{46.9} & 70.0 & 1.3 & \textbf{3.0} & 23.7 & \textbf{21.0} & 24.3 \\
NTK-Dynamic $\times16$ & 0.6 & 35.9 & 39.8 & 0.2 & 0.4 & 16.4 & 6.2 & 14.2 \\
Self-Extend & 8.9 & 44.2 & 67.2 & 0.0 & 0.9 & 21.2 & 20.2 & 23.2 \\
DPE & 0.0 & 0.0 & 3.0 & 0.0 & 0.0 & 6.5 & 0.0 & 1.3 \\
Jet-Long & 4.4 & 42.4 & 65.0 & 0.0 & 2.7 & 22.6 & 17.0 & 22.0 \\
ReRoPE & 6.2 & 41.2 & 63.8 & 0.7 & 0.0 & 23.5 & 18.1 & 21.9 \\
DCA & 7.6 & 46.5 & 65.8 & 0.0 & 1.3 & 24.1 & 20.1 & 23.6 \\
\textbf{\ours{} (ours)} & \textbf{12.6} & 44.3 & \textbf{71.6} & \textbf{1.7} & 1.0 & \textbf{28.3} & 20.8 & \textbf{25.8} \\
\midrule
\multicolumn{9}{@{}l}{\emph{Jet-Nemotron-4B}} \\
YaRN $\times4$ & 12.2 & 32.3 & 82.2 & 1.0 & 0.1 & 25.5 & 2.1 & 22.2 \\
NTK-Dynamic $\times4$ & 11.7 & 32.4 & 82.9 & 1.0 & 0.0 & 27.3 & 5.2 & 22.9 \\
Self-Extend & 12.5 & 31.9 & 83.1 & 0.5 & 0.1 & 27.4 & 5.6 & 23.0 \\
DPE & 13.6 & 33.6 & 83.6 & 1.2 & 0.0 & 26.8 & \textbf{6.6} & 23.6 \\
Jet-Long & 12.6 & 32.3 & 83.1 & 0.7 & 0.1 & 27.0 & 4.5 & 22.9 \\
ReRoPE & \textbf{21.5} & 34.0 & 83.2 & \textbf{1.8} & \textbf{0.2} & \textbf{31.0} & 1.1 & \textbf{24.7} \\
DCA & 13.7 & 33.8 & 84.3 & 0.6 & 0.0 & 25.6 & 3.9 & 23.1 \\
\textbf{\ours{} (ours)} & 21.2 & \textbf{36.8} & \textbf{84.4} & 1.4 & 0.0 & 27.4 & 1.9 & \textbf{24.7} \\
\midrule
\multicolumn{9}{@{}l}{\emph{Qwen3-8B}} \\
YaRN $\times4$ & 59.1 & 52.5 & 82.1 & 16.9 & 15.5 & 46.2 & 31.7 & 43.4 \\
NTK-Dynamic $\times4$ & 63.8 & 53.4 & 67.1 & 12.7 & 12.8 & 42.0 & 30.5 & 40.3 \\
Self-Extend & 74.2 & 55.2 & 82.3 & 20.9 & 12.6 & \textbf{49.6} & 32.4 & 46.8 \\
DPE & 70.0 & 54.5 & 82.6 & 17.4 & 8.3 & 47.5 & 32.3 & 44.7 \\
Jet-Long & \textbf{75.4} & 54.4 & 81.6 & 18.1 & 10.6 & 47.0 & 33.4 & 45.8 \\
ReRoPE & 60.2 & 50.5 & 85.5 & 19.1 & 13.2 & 44.4 & 33.4 & 43.7 \\
DCA & 51.1 & 52.9 & 83.2 & 8.6 & 4.4 & 48.7 & 28.9 & 39.7 \\
\textbf{\ours{} (ours)} & 74.7 & \textbf{56.7} & \textbf{86.3} & \textbf{22.3} & \textbf{16.4} & 47.9 & \textbf{34.6} & \textbf{48.4} \\
\midrule
\multicolumn{9}{@{}l}{\emph{Qwen3-235B-A22B}$^*$ (first 40 test items of every dataset)} \\
YaRN $\times4$ & 86.1 & 60.1 & 87.0 & 29.8 & 30.2 & 54.2 & \textbf{54.5} & 57.4 \\
NTK-Dynamic $\times4$ & 76.6 & 60.5 & 75.5 & 27.1 & 24.7 & 57.3 & 47.9 & 52.8 \\
Self-Extend & \textbf{97.2} & \textbf{64.7} & 85.0 & 31.4 & 30.8 & 58.7 & 49.1 & \textbf{59.5} \\
DPE & 93.8 & 62.4 & 85.5 & \textbf{33.6} & 29.6 & \textbf{59.7} & 49.6 & 59.2 \\
Jet-Long & 95.0 & 63.5 & 83.0 & 26.8 & 25.8 & 50.6 & 47.4 & 56.0 \\
ReRoPE & 67.5 & 63.0 & 88.0 & 29.3 & \textbf{32.3} & 55.4 & 48.8 & 54.9 \\
DCA & 87.7 & 62.5 & 82.5 & 24.5 & 25.3 & 50.4 & 43.1 & 53.7 \\
\textbf{\ours{} (ours)} & 77.5 & \textbf{64.7} & \textbf{89.5} & 27.3 & 30.1 & 52.6 & 51.2 & 56.1 \\
\bottomrule
\end{tabular}